\documentclass{article}
\usepackage{microtype,graphicx,booktabs}
\usepackage[hyperfootnotes=false]{hyperref}
\usepackage[final]{r2spreprint}
\usepackage{amsmath,amssymb,amsthm}
\usepackage{pgfplots}
\pgfplotsset{compat=1.18}
\usetikzlibrary{decorations.pathreplacing}
\definecolor{writeblue}{RGB}{32,80,142}
\definecolor{calorange}{RGB}{178,44,40}
\definecolor{axisgrey}{RGB}{83,89,96}
\newcommand{\R}{\mathbb{R}}
\newcommand{\softmax}{\operatorname{softmax}}
\newcommand{\im}{\operatorname{im}}
\newtheorem{proposition}{Proposition}
\preprinttitlerunning{Regular-to-Singular Transfer of Statistical Models}
\hypersetup{pdfsubject={Statistical estimation, predictive transfer and model editing}}
\begin{document}
\twocolumn[
\preprinttitle{Regular-to-Singular Transfer of Statistical Models:\texorpdfstring{\\}{ }Which Statistics Should a Frozen Network Receive?}
\preprintsetsymbol{eqthird}{*}
\preprintsetsymbol{corr}{\dag}
\begin{preprintauthorlist}
\preprintauthor{Yuyang Zhang}{mcgill}\preprintto
\preprintauthor{Siming Zhang}{shu,hkust,fudan}\preprintto
\preprintauthor{Li Wei Wang}{mcgill,eqthird}\preprintto
\preprintauthor{Chunlin Ren}{ntu,eqthird}\par\vspace{3pt}
\preprintauthor{Weihan Xu}{mcgill,eqthird}\preprintto
\preprintauthor{Xuehai Zhou}{mcgill,eqthird}\preprintto
\preprintauthor{Qihuang Zhang}{mcgill,corr}
\end{preprintauthorlist}
\preprintaffiliation{mcgill}{McGill University}
\preprintaffiliation{shu}{Shanghai University}
\preprintaffiliation{hkust}{The Hong Kong University of Science and Technology}
\preprintaffiliation{fudan}{Fudan University}
\preprintaffiliation{ntu}{Nanyang Technological University}
\preprintemails{Emails: \texttt{\{yuyang.zhang, li.w.wang, weihan.xu, xuehai.zhou\}@mail.mcgill.ca}, \texttt{siminchang@shu.edu.cn}, \texttt{chunlin001@e.ntu.edu.sg}.}
\preprintcorrespondingauthor{Qihuang Zhang}{\texttt{qihuang.zhang@mcgill.ca}}
\preprintkeywords{statistical model transfer, singular models, functional estimation, model editing, survival analysis}
\vskip 0.26in
]
\printAffiliationsAndNotice{\preprintEqualThird}

\begin{abstract}
When a statistical model is refitted on new data, which few numbers should it export to update a frozen pretrained network without sharing raw observations? We formulate this problem, regular-to-singular transfer (R2S), in prediction space, because the parameters of the two models are not comparable. For a ridge-regularized linear update on a shared set of unlabeled inputs, we construct $r$ summary statistics that combine the variation of the source model with the sensitivity of the recipient features. We prove that no continuous $r$-number summary has a smaller worst-case excess loss relative to the update that uses every support prediction. For updates through a monotone nonlinear decoder, we show that matching every support prediction can leave predictions on new inputs undetermined, and we derive the minimum-norm edit that attains a given set of them. In RNA--protein regressions transferred into frozen scGPT features, fewer than half of the statistics needed to reproduce the full update recovered nearly all of its fidelity in three cohorts. That full update itself captured only a small part of the change in the source model. Therefore, the main limit was the frozen readout and not the number of values sent. The decoder update also installed each of three survival models into the same scGPT checkpoint, and the installed models retained prognostic information in an external breast cancer cohort. In Pythia language models from 70M to 2.8B parameters, 32 coarse next-token counts closed part of the loss gap between an empty embedding slot and the native representation of the word at every model size.
\end{abstract}

\section{Introduction}
Suppose a genomics laboratory doubles its paired single-cell RNA--protein assays and refits a statistical regression. A collaborating group deploys a frozen pretrained foundation network to predict surface proteins from a smaller gene panel, and its current readout already approximates the laboratory's previous fit. Raw patient cells cannot be sent, and the two models share neither architecture nor input dimension. To update the deployed network, should the source lab transmit a handful of updated example predictions, the largest coordinate changes of its own regression, or $r$ summary statistics tailored specifically to what the frozen network can express?

\begin{figure*}[t]
\centering
\includegraphics[width=\textwidth]{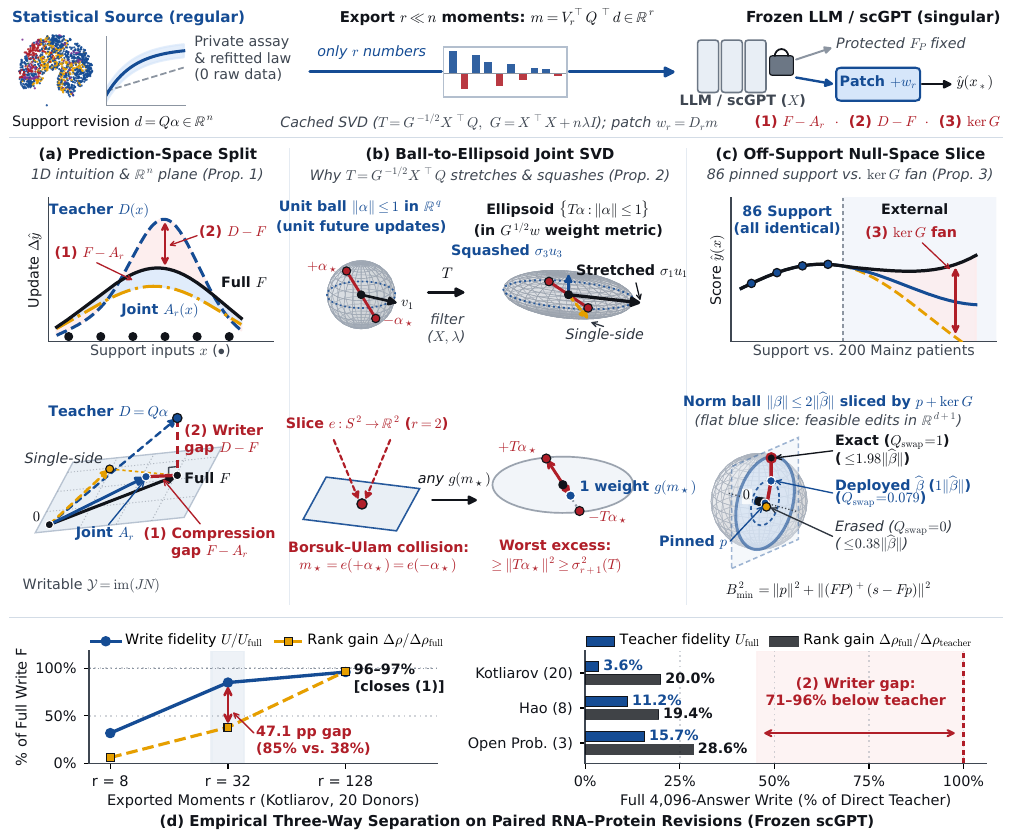}
\caption{\textbf{Regular-to-singular transfer (R2S): protocol, 1D/3D geometry and empirical separation.} \textbf{Top:} Refitting a statistical source on private data (illustrated by a Slide-seqV2 embryo assay and refitted regression; zero raw data shared) yields centered change $d=D=Q\alpha\in\R^n$ across $n$ shared unlabeled inputs ($Q\in\R^{n\times q}$ orthonormal source basis, $\alpha\in\R^q$ update coordinates). Sending only $r\ll n$ joint moments $m=V_r^\top Q^\top d\in\R^r$, the frozen recipient (LLM or scGPT, features $X$, $G=X^\top X+n\lambda I$, ridge penalty $\lambda>0$) adds readout patch $w_r=D_r m=G^{-1}X^\top QV_r m$ for $\hat y(x_*)$ while holding protected outputs $F_P$ fixed. \textbf{(a)} On 1D curves and in $\R^n$ (writable tangent space $\mathcal{Y}=\im(JN)$), $r$-moment write $A_r$ and full $n$-answer write $F$ (unlike misaligned single-side summaries) split error into \textbf{(1)} compression gap $F-A_r$ and \textbf{(2)} writer gap $D-F$ ($\perp\mathcal{Y}$ for $\lambda=0$, Prop.~\ref{prop:compat}; $\lambda$-shrunk in \S\ref{sec:moments}). \textbf{(b)} $T=G^{-1/2}X^\top Q$ maps the unit update ball $\|\alpha\|\le 1$ in $\R^q$ onto the writable ellipsoid $\{T\alpha:\|\alpha\|\le 1\}$ in $G^{1/2}w$ metric: $X$-aligned modes stretch ($\sigma_1 u_1$), $X$-orthogonal or $\lambda$-shrunk modes are \emph{squashed} ($\sigma_3 u_3$), and single-side axes miss principal axes. On the sphere slice $S^r\subset\operatorname{span}(v_1,\ldots,v_{r+1})$ ($S^2\to\R^2$ for $r=2$), any continuous encoder $e$ has an antipodal collision $m_\star=e(+\alpha_\star)=e(-\alpha_\star)$ (Borsuk--Ulam), forcing any single decoded weight $g(m_\star)$ to incur excess $\ge\|T\alpha_\star\|^2\ge\sigma_{r+1}^2(T)$ (Prop.~\ref{prop:messages}). \textbf{(c)} Inside a monotone decoder (support matrix $G$, external features $F$, projector $P=I-G^+G$, target shifts $s$), edits $\beta\in\R^{d+1}$ match identically on 86 support inputs yet fan out on 200 Mainz patients (\textbf{(3)} $\ker G$); in a 3D slice, flat plane $p+\ker G$ ($p=G^+G\widehat\beta$) cuts norm ball $\|\beta\|\le 2\|\widehat\beta\|$ in a \emph{flat solid disk} spanning erased ($Q_{\mathrm{swap}}=0$), deployed $\widehat\beta$ ($0.079$) and exact contrasts ($Q_{\mathrm{swap}}=1$) with minimum norm $B_{\min}^2$ (Prop.~\ref{prop:finite}). \textbf{(d)} Across seven RNA--protein revisions in frozen scGPT ($U$: explained teacher change; $\Delta\rho$: Spearman gain vs.\ measured proteins; donor counts in parentheses), $r=32$ retains $85.0\%$ of full-write $U$ vs.\ $37.9\%$ of $\Delta\rho$ ($47.1$\,pp gap, $96$--$97\%$ at $r=128$; left), while 4,096-answer writing absorbs $3.6$--$15.7\%$ of teacher $U$ and $19.4$--$28.6\%$ of $\Delta\rho$ ($71$--$96\%$ writer gap; right).}
\label{fig:messages}
\vspace{-10pt}
\end{figure*}

This asymmetric update problem arises whenever interpretable statistical models and overparameterized neural networks evolve on different data scopes, privacy boundaries or update cycles. A clinical biostatistics group may refit a survival law on censored follow-up cohorts that cannot leave a hospital firewall; a corpus study may release coarse token-transition histograms without disclosing the underlying text. Standard parameter merging does not apply because the two models live in incompatible parameter spaces, while conventional knowledge distillation typically assumes thousands of point queries or direct gradient training on raw contexts. We call the communication-constrained installation of refitted statistical estimates into an overparameterized recipient \emph{regular-to-singular transfer} (R2S): \emph{regular} on the sender side, where estimable functionals have well-behaved sampling laws and lie in a low-dimensional prediction subspace, and \emph{singular} on the receiver side, where redundant neural parameters are nonidentifiable and distinct parameter edits can induce identical predictions on any finite support \citep{watanabe}. Working in prediction space rather than parameter space makes the analysis applicable to both redundant and identifiable recipients.

As summarized in Figure~\ref{fig:messages}, our central finding is that updating a frozen network involves three distinct phenomena that are often conflated: \textbf{(1) message compression} (how closely an $r$-number export approximates an unrestricted write using all $n$ support predictions), \textbf{(2) the unrestricted writer ceiling} (how much of the statistical teacher's true revision the frozen network representation and regularization can absorb even with unlimited communication), and \textbf{(3) off-support continuation ambiguity} (how much freedom remains on new inputs after matching every support prediction). Separating these three quantities yields three contributions:
\begin{itemize}
\item \textbf{Minimax-optimal joint moment exports (\S\ref{sec:framework}--\ref{sec:moments}; Figure~\ref{fig:messages}a,b).} After separating source information from recipient expressivity locally (Proposition~\ref{prop:compat}), we construct a cached $r$-moment export from the joint singular value decomposition of source variation and regularized network features. Proposition~\ref{prop:messages} proves that no continuous $r$-number encoder, linear or nonlinear, can achieve smaller worst-case excess loss over a full ridge write.
\item \textbf{Empirical separation of compression, write capacity and task gain (\S\ref{sec:messages}; Figure~\ref{fig:messages}a,d).} Across seven paired RNA--protein revisions transferred into frozen scGPT features, 128 joint moments per protein recover $96$--$98\%$ of full 4,096-answer write fidelity, removing nearly all compression loss. Yet at an intermediate 32-number budget, fidelity to the full write ($71$--$85\%$) substantially overstates retained rank gain against measured proteins ($38$--$67\%$), and full transmission itself absorbs only $3.6$--$15.7\%$ of teacher change ($19.4$--$28.6\%$ of direct teacher rank gain).
\item \textbf{Nonlinear decoder inversion and coarse-histogram dictionary writes (\S\ref{sec:construction}--\ref{sec:language}).} For a strictly monotone decoder, closed-form rank-one inversion installs three distinct parametric and semiparametric survival laws into one shared scGPT checkpoint ($C=0.615$--$0.665$ across 200 external Mainz patients), while Proposition~\ref{prop:finite} characterizes the exact edit norm needed to realize specified external continuations under fixed support scores (Figure~\ref{fig:messages}c) and Section~\ref{sec:biology} shows a 20-for-20 donor ordering reversal between level refitting and increment fitting when switching from assay correlation to revision fidelity. Finally, when the source exposes only coarse successor-count histograms without raw sentences (\S\ref{sec:language}), a single-pass reference-dictionary write into frozen Pythia-160M outperforms 4,096-context output calibration, kernel ridge and matched count distillation, while single-slot whole-word installation transfers across six Pythia checkpoints from 70M to 2.8B (Table~\ref{tab:regimes}).
\end{itemize}
\section{Regular-to-Singular Transfer}
\label{sec:framework}
We formalize R2S around three ingredients declared before any update occurs:
(i) \emph{what the source exports}: estimable prediction functionals $a(\widehat\theta)$ evaluated on a shared unlabeled support panel $A$ (together with response units, link functions and optional sample-size or precision metadata, but never raw training observations);
(ii) \emph{what the recipient may modify}: predictions $F_A(u)$ controlled by an allowed parameter edit $u$ (such as a linear readout patch, a low-rank internal decoder edit or a single vocabulary embedding row), starting from the currently deployed state $u=0$; and
(iii) \emph{what must remain undisturbed}: protected responses $F_P(u)$ on designated inputs or subspaces $P$.

To install a refitted estimate, a writer solves a regularized prediction-matching problem in common response units:
\begin{equation}
 \min_u\ D_A\big(a(\widehat\theta),F_A(u)\big)+\lambda\Omega(u)
 \quad\text{s.t.}\quad F_P(u)=F_P(0).
 \label{eq:general}
\end{equation}
Once $u$ is installed, the network makes predictions on new inputs standalone, without querying the statistical source. When updating an already-deployed approximation rather than writing from scratch, one can match either the new prediction levels directly or the \emph{revision increments} relative to each model's previous predictions; as we show in Section~\ref{sec:construction}, these two choices coincide for linear writes with fixed regularization but diverge sharply inside nonlinear decoders whenever the prior approximation has error.

\subsection{Which Changes Can Be Transferred Locally?}
Before restricting communication bandwidth, we ask whether a proposed export $a(\theta)$ carries enough information, and whether the frozen network has enough writable flexibility, to transfer a target functional $b(\theta)$ (for example, predictions on held-out test cells). Consider a regular statistical source near $\theta_\star$ with exported signature $a(\theta)$ and broader target $(a(\theta),b(\theta))$, whose local Jacobians are $H=Da(\theta_\star)$ and $M=D(a,b)(\theta_\star)$. Suppose the recipient starts at a compatible state $u_\star$ matching the source at $\theta_\star$. Let $J$ denote the Jacobian of the stacked recipient responses $(F_A,F_B)$ with respect to allowed edits $u$, and let the columns of $N$ span $\ker J_P$, the subspace of parameter edits that leave protected responses $F_P$ unchanged to first order.

\begin{proposition}[Local compatibility]\label{prop:compat}
A differentiable write taking only the export $a(\theta)$ as input can reproduce all first-order changes of $(a,b)$ around $\theta_\star$, while preserving protected responses $F_P$ to first order, if and only if
\begin{equation}
 \ker H\subseteq\ker M,\qquad \im M\subseteq\im(JN).
 \label{eq:condition}
\end{equation}
\end{proposition}
Equation~\eqref{eq:condition} separates sender sufficiency from receiver capacity. The first condition ($\ker H\subseteq\ker M$, \emph{export sufficiency}) requires that two parameter shifts of the statistical model producing the same exported summary $a$ also agree on the target predictions $b$; otherwise no decoder can distinguish them. The second condition ($\im M\subseteq\im(JN)$, \emph{recipient expressivity}) says that every prediction change producible by the statistical source must lie inside the protected tangent response space $\im(JN)$ of the frozen network. Appendix~\ref{app:proof} constructs the writer derivative explicitly and propagates the source's asymptotic sampling distribution via the delta method without inverting a singular network Fisher matrix.

When exact compatibility fails, an elementary orthogonal projection quantifies how much error comes from each side. Stack a set of candidate source parameter perturbations as columns of $R$, and let $C$ select or mean-center the target output contrasts. Writing $D=CMR$ for the desired teacher prediction changes, $X=HR$ for the exported changes, and $Y=CJN$ for the network's protected writable response basis (with orthogonal projectors $P_X=X^+X$ and $P_Y=YY^+$), the minimum local squared error over all linear writes $T$ decomposes into two orthogonal terms:
\begin{align}
 \min_T\|D-YTX\|_F^2
 &=\underbrace{\|D(I-P_X)\|_F^2}_{\text{invisible in export}} \nonumber\\
 &\quad+\underbrace{\|(I-P_Y)DP_X\|_F^2}_{\text{outside network response space}} .
 \label{eq:split}
\end{align}
The first term measures \emph{export blindness} (target changes lost before reaching the writer), whereas the second measures the \emph{recipient subspace ceiling} (exported changes orthogonal to what the protected frozen features can represent). Dividing Eq.~\eqref{eq:split} by $\|D\|_F^2$ and subtracting from one gives an oracle upper bound on local explained revision energy; our finite-sample experiments in Sections~\ref{sec:messages}--\ref{sec:biology} directly evaluate its empirical counterpart on held-out donors.

\section{Choosing What a Source Should Report}
\label{sec:moments}
Proposition~\ref{prop:compat} characterizes when lossless transfer is possible, but sending an entire $n$-input prediction vector at every refit is often wasteful or impractical. Suppose a source model will be refitted repeatedly and each update can transmit only $r$ real numbers ($r\ll n$). Which $r$ numbers should the source report, and can we choose the encoder \emph{once at setup}, before seeing any future refit?

Consider an agreed unlabeled support panel of $n$ inputs. Suppose centered prediction revisions $d\in\R^n$ of the statistical source lie in a known $q$-dimensional subspace spanned by an orthonormal basis $Q\in\R^{n\times q}$ (for example, in a linear or generalized-linear basis regression with design matrix $Z$, $Q$ is simply an orthonormal basis for the centered columns of $Z$, so any refitted change takes the form $d=Q\alpha$ for some coordinate vector $\alpha\in\R^q$). On the same $n$ support inputs, let $X\in\R^{n\times p}$ denote the centered frozen feature matrix (or protected tangent response matrix) of the recipient network; an optional scalar intercept can carry any global mean shift separately.

\paragraph{Why single-side summaries fail: the joint operator.}
If communication were unrestricted and the source sent all $n$ revised values $d=Q\alpha$, a ridge writer with penalty $\lambda>0$ would install readout weights $w\in\R^p$ minimizing
\begin{equation}
 L(w,\alpha)=\|Xw-Q\alpha\|^2+n\lambda\|w\|^2,\quad \lambda>0.
 \label{eq:full}
\end{equation}
Writing $G=X^\top X+n\lambda I$ for the regularized recipient Gram matrix, the unrestricted ridge solution is $w_{\rm full}(\alpha)=G^{-1}X^\top Q\alpha$, and any candidate weight vector $w$ incurs excess regularized loss $\|G^{1/2}(w-w_{\rm full}(\alpha))\|^2$ over this full write. This excess norm is governed directly by the \emph{joint transfer operator}
\begin{equation}
 T=G^{-1/2}X^\top Q=U\Sigma V^\top ,
 \label{eq:operator}
\end{equation}
where $\sigma_1\ge\sigma_2\ge\cdots\ge 0$ are the singular values of $T$.

\paragraph{Which directions matter to both models?}
Figure~\ref{fig:messages}b shows a two-dimensional section of the solid unit ball $\{\alpha\in\R^q:\|\alpha\|\le1\}$. This ball specifies the revisions over which we measure worst-case loss. In coordinates $G^{1/2}w$, their full ridge writes form the ellipsoid $\{T\alpha:\|\alpha\|\le1\}$. A unit revision along a right singular vector $v_j$ produces $Tv_j=\sigma_j u_j$, where $u_j$ is the corresponding left singular vector. The larger $\sigma_j$ is, the more the full write changes in this direction. In fact,
\[
 \sigma_j^2=(Qv_j)^\top X(X^\top X+n\lambda I)^{-1}X^\top(Qv_j)<1.
\]
The axis is short when $Qv_j$ lies mostly outside the column space of $X$ or aligns with feature directions strongly attenuated by ridge regularization. Omitting that coordinate has little effect on the full write. A source-only summary can favor just such a direction, while a feature-only summary can favor a direction the source rarely or never produces.

\paragraph{One-time setup and $r$-moment updates.}
Equation~\eqref{eq:operator} yields a two-phase protocol requiring no task labels at setup (Figure~\ref{fig:messages}a). \emph{At setup}, both parties compute the top $r$ right singular vectors $V_r\in\R^{q\times r}$ of $T$: the source caches the $r\times n$ encoder $V_r^\top Q^\top$ (or $V_r^\top Q^\top Z$ directly in parameter space), and the recipient caches the $p\times r$ decoder $D_r=G^{-1}X^\top QV_r$. \emph{At each refit}, the source transmits only $r$ joint moments and the recipient adds a single linear patch to its existing readout:
\begin{align}
 m &= V_r^\top Q^\top d\in\R^r, &
 w_r &= G^{-1}X^\top QV_r\,m.
 \label{eq:install}
\end{align}
When a linear statistical model updates its parameter vector by $\Delta\beta$, the message $m=(V_r^\top Q^\top Z)\Delta\beta$ is computed by a single small matrix--vector product without re-evaluating the 4,096 support inputs or recomputing an SVD, and inference uses the patched readout alone.

\begin{proposition}[Minimax optimality over all continuous $r$-number exports]\label{prop:messages}
For any budget $r<q$, consider \emph{any} continuous encoder $e:\R^q\to\R^r$ mapping source revisions $\alpha$ into $r$ real numbers and \emph{any} (possibly nonlinear) decoding rule $g:\R^r\to\R^p$. The smallest achievable worst-case excess loss relative to the unrestricted ridge write~\eqref{eq:full} over the unit revision ball $\|\alpha\|\leq1$ is
\begin{equation}
 \inf_{e,g}\sup_{\|\alpha\|\leq1}
 \big\{L(g(e(\alpha)),\alpha)-\min_w L(w,\alpha)\big\}
 =\sigma_{r+1}^2(T),
 \label{eq:worst}
\end{equation}
and the linear $r$-moment protocol~\eqref{eq:install} attains this optimum (taking $\sigma_{j}=0$ for $j>\min(p,q)$). Under an isotropic prior $\mathbb E[\alpha\alpha^\top]=I$, Eq.~\eqref{eq:install} also minimizes expected excess loss among all linear encoders and decoders, attaining $\sum_{j>r}\sigma_j^2(T)$.
\end{proposition}
\begin{proof}
Completing the square in Eq.~\eqref{eq:full} shows $L(w,\alpha)-\min_{w'}L(w',\alpha)=\|G^{1/2}w-T\alpha\|^2$. Installing $w_r$ in Eq.~\eqref{eq:install} sets $G^{1/2}w_r=U_r\Sigma_r V_r^\top\alpha$, capturing the $r$ longest semi-axes of the writable ellipsoid and leaving only the truncated singular tail $\|(I-U_rU_r^\top)T\alpha\|^2\le\sigma_{r+1}^2(T)\|\alpha\|^2$. For the converse only, restrict $e$ to the unit sphere $S^r$ in $\operatorname{span}(v_1,\dots,v_{r+1})$. Borsuk--Ulam gives an antipodal pair $\pm\alpha_\star$ with the same message $m_\star=e(\alpha_\star)=e(-\alpha_\star)$ \citep{devore}. The common transformed weight vector $G^{1/2}g(m_\star)$ must be at squared distance at least $\|T\alpha_\star\|^2\ge\sigma_{r+1}^2(T)$ from at least one of $\pm T\alpha_\star$. The expected linear bound follows from the Eckart--Young Frobenius optimality of rank-$r$ SVD truncation.
\end{proof}

\paragraph{What Proposition~\ref{prop:messages} does and does not guarantee.}
Proposition~\ref{prop:messages} guarantees optimal \emph{compression of the full ridge write}: on any new test feature matrix $X_*$, omitting singular directions beyond $r$ adds at most $\|X_*G^{-1/2}\|_{\rm op}\,\sigma_{r+1}(T)\|\alpha\|$ in prediction norm relative to sending all $n$ support answers. For example, on the shared support write $D=d$, $F=Xw_{\rm full}$ and $A_r=Xw_r$ (Figure~\ref{fig:messages}a). Then $D-A_r=(D-F)+(F-A_r)$. The bound controls the compression term $F-A_r$. The remaining error $D-F$ depends on the features and the penalty. Since $X^\top(D-F)=n\lambda w_{\rm full}$, the two terms need not be orthogonal in prediction space. Moreover, the bound counts real coordinates on a fixed shared support design rather than quantized bits or differential privacy. Whether removing compression error suffices to transfer the empirical benefit of new data must therefore be tested directly against measured outcomes.

\section{Seven Revisions of a Protein Predictor}
\label{sec:messages}
\paragraph{Experimental setup: updating frozen scGPT from refitted CITE-seq regressions.}
We test Proposition~\ref{prop:messages} in the motivating multi-omics scenario. A statistical source laboratory fits multi-output scLinear-style least-squares regressions \citep{sclinear} predicting surface protein abundance (ADT) from paired single-cell RNA on a 300-component RNA basis ($q=299$ centered revision coordinates). A recipient deploys frozen 512-dimensional context embeddings from pretrained scGPT \citep{scgpt} restricted to a 512-gene panel, sharing an unlabeled support set of $n=4{,}096$ profiles with the source. To simulate seven sequential data expansions without overlap, we drew seven disjoint blocks of $8{,}192$ training cells from the Open Problems CITE-seq atlas \citep{challenge} (excluding all support cells), and in each block refitted the statistical teacher from its initial $1{,}024$-cell subsample to all $8{,}192$ cells. Every transfer method starts from the same initial ridge readout of the $1{,}024$-cell teacher and updates readout slopes using fixed ridge penalty $\lambda=0.1$. Sending all $q=299$ joint moments reproduces the full 4,096-answer ridge weight update to machine precision (relative error $<4\times10^{-15}$). We center the primary comparison at $r=32$ numbers per protein and evaluate matched single-design and joint exports across $r\in\{8,32,128\}$ on identical frozen states.

\paragraph{Two distinct evaluation metrics: revision fidelity ($U$) versus measured rank gain ($\Delta\rho$).}
Because mimicking a statistical teacher's update is not synonymous with improving predictions against ground-truth assays, we evaluate every installed update on held-out donors using two complementary metrics averaged equally across donors:
\begin{enumerate}
\item \textbf{Revision fidelity ($U$, teacher-tracking accuracy):} Within each held-out donor $i$, stack the mean-centered teacher prediction changes across cells, proteins and the seven revisions into $D_i$, and stack the recipient's installed prediction changes into $A_i$. Define the fraction of teacher revision variance explained by the write:
\begin{equation}
 U_i=1-\frac{\|A_i-D_i\|_F^2}{\|D_i\|_F^2} .
 \label{eq:revision}
\end{equation}
Making no update ($A_i=0$) yields $U_i=0$, reproducing the teacher's revision exactly yields $U_i=1$, and moving in the wrong direction yields $U_i<0$.
\item \textbf{Measured rank gain ($\Delta\rho$, ground-truth biological utility):} Within each donor, compute the change in cell-level Spearman rank correlation between predicted and \emph{experimentally measured} surface protein abundance after the update, averaged over antigens and revisions.
\end{enumerate}
Our primary external evaluation cohort is \citet{kotliarov} ($n=20$ independent human blood donors, 62 matched antigens), complemented by \citet{hao} ($n=8$ donors, 99 antigens) and held-out Open Problems profiles ($n=3$ donors, 134 antigens).

\begin{table*}[t]
\centering
\caption{Updating a frozen scGPT protein readout across communication budgets ($r\in\{8,32,128\}$ scalars per protein versus all $4{,}096$ support answers, $\lambda=0.1$). Columns report donor-averaged revision fidelity $U$ (Eq.~\eqref{eq:revision}, fraction of centered teacher change explained) and measured rank gain $\Delta\rho$ (change in within-donor Spearman correlation with ground-truth surface protein) across three multi-antigen cohorts: Kotliarov ($n=20$ external donors), Hao ($n=8$ external donors) and held-out Open Problems profiles ($n=3$ donors). The direct statistical source operates on its own full RNA basis from its own starting fit.}
\label{tab:moments}
\small
\setlength{\tabcolsep}{7pt}
\begin{tabular}{@{}lrrrrrr@{}}
\toprule
& \multicolumn{2}{c}{Kotliarov, 20 donors} & \multicolumn{2}{c}{Hao, 8 donors} & \multicolumn{2}{c}{Open Problems, 3 donors}\\
\cmidrule(lr){2-3}\cmidrule(lr){4-5}\cmidrule(l){6-7}
Message per protein & $U$ & $\Delta\rho$ & $U$ & $\Delta\rho$ & $U$ & $\Delta\rho$\\
\midrule
32 individual answers, random & $-.61235$ & $-.04410$ & $-.97778$ & $-.03254$ & $-.92399$ & $-.05816$\\
32 individual answers, design-based & $-.00185$ & .00060 & $-.00009$ & .00105 & .00585 & .00067\\
32 source principal directions & .02634 & .00412 & .06342 & .00146 & .10713 & .00904\\
32 recipient principal directions & .02395 & .00528 & .06380 & .00145 & .09528 & .00950\\
32 joint moments, scrambled & $-.04802$ & $-.00868$ & $-.08203$ & $-.00643$ & $-.10032$ & $-.00797$\\
32 joint moments & .03091 & .00463 & .07952 & .00240 & .11617 & .01037\\
\midrule
8 source principal directions & .01061 & .00014 & .02765 & $-.00060$ & .03722 & .00286\\
8 recipient principal directions & .01136 & .00009 & .02514 & $-.00028$ & .03395 & .00251\\
8 joint moments & .01157 & .00074 & .02872 & $-.00023$ & .03552 & .00273\\
\midrule
128 source principal directions & .03387 & .00925 & .09925 & .00406 & .14280 & .01343\\
128 recipient principal directions & .02849 & .01174 & .09933 & .00479 & .14437 & .01492\\
128 joint moments & .03493 & .01183 & .10965 & .00491 & .15443 & .01519\\
\midrule
Full ridge write (4,096 answers) & .03638 & .01222 & .11193 & .00483 & .15727 & .01558\\
Direct statistical source & 1 & .06119 & 1 & .02484 & 1 & .05446\\
\bottomrule
\end{tabular}
\end{table*}

\paragraph{At $r=32$: fidelity improves reliably but overstates retained task gain.}
Table~\ref{tab:moments} shows a clear ordering at $r=32$. Sending 32 random point predictions severely degrades the readout ($U=-0.612$ on Kotliarov), design-selected point predictions barely move it ($U=-0.00185$), and scrambling the encoder--decoder correspondence destroys transfer ($U=-0.04802$). By contrast, 32 joint moments achieve positive revision fidelity $U=0.03091$ ($95\%$ paired donor bootstrap $[0.02921,0.03254]$) and positive rank gain $\Delta\rho=0.00463$ ($[0.00383,0.00546]$) on Kotliarov, improving all $20/20$ donors and all $7/7$ revision blocks (exact sign $p=2^{-6}=0.0156$ under independent fair signs, noting shared support features across blocks).

Comparing $r=32$ against the unrestricted 4,096-answer ridge write separates teacher-tracking compression from downstream assay gain (Figure~\ref{fig:messages}d, left): on Kotliarov, 32 joint moments already capture $85.0\%$ of the full write's revision fidelity ($0.03091/0.03638$) while retaining $37.9\%$ of its measured rank gain ($0.00463/0.01222$, a $47.1$-percentage-point difference; corresponding ratios on Hao and Open Problems are $71.0\%$ vs.\ $49.7\%$ and $73.9\%$ vs.\ $66.6\%$). At $r=32$, joint moments exceed both source-only and recipient-only principal directions on revision fidelity $U$ across all three cohorts ($+0.00457$ over source directions and $+0.00696$ over recipient directions on Kotliarov, both $95\%$ paired intervals strictly above zero) and achieve the highest $\Delta\rho$ on Hao and Open Problems, demonstrating that joint SVD weighting reliably concentrates limited bandwidth onto expressible teacher updates.

\paragraph{Matched budgets and saturation of the full-write ceiling.}
Expanding communication to $r=128$ numbers per protein ($32\times$ fewer scalars than 4,096 point answers, and $2.34\times$ fewer than the $q=299$ lossless source coordinates) closes the compression gap almost completely: across all three cohorts, 128 joint moments outperform both source-only and recipient-only principal directions on \emph{both} $U$ and $\Delta\rho$, retaining $96.0\%$, $98.0\%$ and $98.2\%$ of full-write fidelity $U$ and $96.8\%$, $101.7\%$ and $97.5\%$ of full-write $\Delta\rho$ (Appendix~\ref{app:matched}). In paired donor comparisons at $r=128$, joint moments improve $U$ over recipient-only directions in every single donor across all three cohorts ($+0.00644$, $+0.01031$ and $+0.01007$).

The last two rows of Table~\ref{tab:moments} compare the unrestricted 4,096-answer ridge write with the direct statistical teacher (Figure~\ref{fig:messages}d, right). Given all 4,096 answers per protein, the single-layer ridge readout ($\lambda=0.1$) absorbs $3.64\%$, $11.19\%$ and $15.73\%$ of teacher change $U$ and recovers $20.0\%$, $19.4\%$ and $28.6\%$ of the direct teacher's rank gain $\Delta\rho$. Thus $r=128$ joint moments virtually saturate what the frozen single-layer readout can represent, cleanly isolating frozen feature geometry and regularization from communication bandwidth (Appendix~\ref{app:messages}, including a spatially buffered 2D Slide-seqV2 mouse-embryo walkthrough where $r=8$ joint moments retain $99.6\%$ of the full spatial write).

\section{Finite Writes Inside a Nonlinear Decoder}
\label{sec:construction}
Sections~\ref{sec:moments}--\ref{sec:messages} assumed we could update a linear readout on top of frozen features. In many pretrained models, however, downstream predictions pass through an existing nonlinear decoding head whose activation geometry and output scale must remain intact. We next show how to write exact finite predictions inside a strictly monotone neural decoder, and prove that matching every support prediction still leaves an explicit affine null space of external continuations (Figure~\ref{fig:messages}c).

\paragraph{Exact rank-one inversion of a monotone decoder.}
Consider a native decoder layer mapping hidden state $h(x)\in\R^d$ to preactivation $z(x)=Wh(x)+d$, followed by an elementwise leaky rectifier $\ell$ with negative-side slope $0<\epsilon\leq1$ and scalar readout $w^\top\ell(z)+b$ ($w\ne0$). Putting $v=w/\|w\|^2$, define the one-dimensional response profile along direction $v$ at input $x$:
\begin{equation}
 q_x(s)=w^\top\ell\big(z(x)+vs\big)+b.
 \label{eq:inverse}
\end{equation}
Because $w^\top v=1$ and every coordinate of $\ell$ has slope in $[\epsilon,1]$, $q_x(s)$ is continuous and strictly increasing with all one-sided slopes in $[\epsilon,1]$. Consequently, any finite teacher target $y_i$ on support input $x_i$ corresponds to a \emph{unique} required preactivation shift $s_i=q_{x_i}^{-1}(y_i)$. Fitting $s_i\approx u^\top h(x_i)+c$ by ridge regression with weights $q'_{x_i}(s_i)^2$ (matching response-unit errors to first order, taking unit slope at rectifier kinks) and installing the rank-one parameter patch
\begin{equation}
 W'=W+v u^\top,\qquad d'=d+vc
 \label{eq:nativewrite}
\end{equation}
yields the exact closed-form prediction $q_x(u^\top h(x)+c)$ on any input $x$, while keeping the native rectifier and readout weights active.

\paragraph{Level refitting versus increment fitting.}
When revising an already-installed shift $a_i$ (currently predicting $q_i(a_i)$) after the statistical teacher changes its answer by $\delta_i=y'_i-y_i$, the nonlinear link breaks the equivalence between fitting levels and fitting differences. To add $\delta_i$ onto the current network output $q_i(a_i)$, the exact required shift increment is
\begin{equation}
 r_i=q_i^{-1}\!\left(q_i(a_i)+\delta_i\right)-a_i.
 \label{eq:increment}
\end{equation}
By the slope bounds on $q_i$, any fitted increment $d_i$ tracks the target revision $\delta_i$ up to an absolute response error bounded between $\epsilon|d_i-r_i|$ and $|d_i-r_i|$. However, fitting $r_i$ preserves whatever baseline error $q_i(a_i)-y_i$ was present in the old network, whereas refitting the new level $q_i^{-1}(y'_i)$ directly corrects the old baseline error at the same time, causing the two updates to diverge whenever the initial network approximation is imperfect (\S\ref{sec:biology}).

\subsection{Sharp Continuation Ambiguity Under Fixed Support Answers}
\label{sec:finite}
Because the same rank-one channel $v$ serves any scalar statistical teacher, we can ask an exact identifiability question: \emph{if a written decoder matches every single prediction on the shared support panel, how much can its predictions still vary on new external patients?} Stack the augmented hidden features $(h(x_i)^\top,1)$ of the $n$ support inputs as rows of $G$, and those of an external evaluation panel as rows of $F$. For any deployed parameter vector $\widehat\beta=(u^\top,c)^\top$, decompose it orthogonally into its support-pinned component $p=G^+G\widehat\beta\in\operatorname{row}(G)$ and the null-space projector $P=I-G^+G$ onto $\ker G$. Given any hypothetical target outcomes $y$ on the external panel, let $s_i=q_i^{-1}(y_i)$ be their required shifts.

\begin{proposition}[Minimum joint edit norm for external targets]\label{prop:finite}
Among all decoder writes $\beta$ producing the exact same support predictions as $\widehat\beta$, external scores $y$ are jointly attainable if and only if $s-Fp\in\im(FP)$. When attainable, the minimum squared Euclidean norm $\|\beta\|^2$ required is
\begin{equation}
 B_{\min}^2=\|p\|^2+\big\|(FP)^+(s-Fp)\big\|^2 .
 \label{eq:budget}
\end{equation}
\end{proposition}
Figure~\ref{fig:messages}c illustrates the geometry of Proposition~\ref{prop:finite}. Because each $q_i$ is strictly monotone, matching all support predictions pins $\beta$ to the affine fiber $p+\ker G$. Any null-space adjustment $Pz\in\ker G$ changes zero support predictions while shifting external preactivations by $FPz$, and its norm adds orthogonally by Pythagoras ($\|\beta\|^2=\|p\|^2+\|Pz\|^2$). Thus, whenever external features have full row rank after projecting out the support ($FP$ full row rank), \emph{arbitrary} finite external predictions can be realized without altering a single support score given sufficient norm budget; only when $FP=0$ (external features lie entirely in the support span) is the continuation unique. Moreover, for any single external patient with feature vector $f$ under edit budget $\|\beta\|\le B$ ($B\ge\|p\|$), Cauchy--Schwarz gives the exact pointwise attainable prediction interval
\[
 \big[q_x(f^\top p-r),\,q_x(f^\top p+r)\big],\qquad r=\sqrt{B^2-\|p\|^2}\,\|Pf\|,
\]
which can cover a target individually even when matching an entire cohort simultaneously exceeds $B$ in Eq.~\eqref{eq:budget} (Appendix~\ref{app:sharp}). Note that Proposition~\ref{prop:finite} audits continuation ambiguity against specified external targets rather than forecasting unseen labels.

\subsection{Survival Transfer and Null-Space Ambiguity on External Patients}
\label{sec:survival}
To test Proposition~\ref{prop:finite} in a clinical survival setting, we fit three parametric and semiparametric survival families (Cox proportional hazards, Weibull and log-normal accelerated failure time models) to the same 200 primary breast-tumor expression profiles with censored clinical follow-up \citep{wang}. Although trained on identical patients, the three statistical families make distinct distributional assumptions and disagree moderately in their five-year log cumulative hazard predictions on new patients. Using 64 separate source profiles for rank-one decoder writing (Eq.~\eqref{eq:nativewrite}) and 22 for scale calibration, we install each of the three survival models individually into the same internal scGPT decoder and evaluate them on 200 external breast-cancer patients from the Mainz cohort \citep{mainz}.

Let $Q_{\rm swap}$ measure the fraction of centered pairwise prediction disagreement among the three statistical teachers that is preserved by their installed neural writes on the 200 external Mainz patients (perfect centered contrasts give $Q_{\rm swap}=1$, while identical external predictions give $Q_{\rm swap}=0$). In deployment, the closed-form rank-one writes preserve a statistically significant inter-family contrast of $Q_{\rm swap}=0.079$ ($95\%$ bootstrap $[0.018,0.143]$) while achieving strong external prognostic concordance across all three transferred laws ($C=0.615$ for Cox, $0.648$ for Weibull and $0.665$ for log-normal AFT, with Weibull and log-normal writes also improving censoring-weighted five-year Brier loss from $0.157$ to $0.119$ and from $0.160$ to $0.115$; Appendix~\ref{app:swapdetail}).

\paragraph{Auditing the open null space.}
Why does so little inter-family contrast survive onto external patients, and could support-set validation have detected it? Fixing all 86 writing and calibration support predictions at their exact deployed values, we apply Eq.~\eqref{eq:budget} across the 200 external Mainz patients (Figure~\ref{fig:messages}c). Relative to the Euclidean norms $\|\widehat\beta\|$ of the three deployed edits, null-space adjustments inside $\ker G$ requiring total edit norm of only $0.149$, $0.230$ and $0.382\,\|\widehat\beta\|$ suffice to make all three models agree \emph{identically} with the native Cox write on every external patient ($Q_{\rm swap}=0$). Conversely, constrained writes of total norm $0.989$, $1.325$ and $1.975\,\|\widehat\beta\|$ reproduce each statistical teacher \emph{exactly} on all 200 external patients ($Q_{\rm swap}=1$). Thus, within twice each deployed edit norm, the three support constraints admit both complete collapse ($Q_{\rm swap}=0$) and exact teacher matching ($Q_{\rm swap}=1$), whereas scalar rescaling of the deployed contrasts moves $Q_{\rm swap}$ negligibly from $0.07905$ to $0.07934$. Support-panel agreement alone therefore cannot certify external behavior inside a redundant decoder.

\subsection{Level Refitting versus Increment Fitting Across 20 Donors}
\label{sec:biology}
Our second nonlinear-decoder study tests our theoretical prediction (Eq.~\eqref{eq:increment}) that installing a refitted prediction level and installing a pure revision increment serve distinct objectives whenever the initial network fit has baseline approximation error. Across eight regression revisions ($1{,}024\to 8{,}192$ training cells) over 50 shared antigens on the 20 external Kotliarov donors (where the statistical teachers gained $+0.0617$ in Spearman correlation), we applied exact rank-one decoder inversion (Eqs.~\eqref{eq:nativewrite}--\eqref{eq:increment}) starting from a common baseline decoder fit per protein, comparing two closed-form update rules: (i) \emph{refitting the new teacher prediction level} $q_i^{-1}(y'_i)$ directly, versus (ii) \emph{fitting the required shift increment} $r_i$ in Eq.~\eqref{eq:increment} to transmit only the revision $\delta_i=y'_i-y_i$. Across \emph{all 20 out of 20 donors}, switching between measured protein correlation and teacher-revision fidelity reverses the relative ordering of the two rules:
\begin{itemize}
\item \textbf{Level refitting} achieves a larger gain in correlation with measured surface protein ($\Delta\rho=+0.02074$, $95\%$ interval $[0.01820,0.02317]$, positive in $20/20$ donors) because overwriting baseline errors in the initial network fit improves absolute predictive accuracy while departing from the pure teacher increment ($U=-1.62012$).
\item \textbf{Increment fitting} avoids overwriting the baseline fit and achieves higher revision fidelity than level refitting in all $20/20$ donors ($\Delta U=+1.624$, $95\%$ interval $[1.312,1.945]$; outperforming matched hidden-state ridge on $U$ by $+0.00150$ $[0.00111,0.00191]$ across $20/20$ donors), although its absolute revision fidelity is small ($U=+0.00358$, $95\%$ interval $[-0.00171,0.00820]$, spanning zero and positive in $13/20$ donors), alongside a positive assay gain ($\Delta\rho=+0.00465$ $[0.00408,0.00527]$, positive in $20/20$ donors).
\end{itemize}
This 20-for-20 ordering reversal motivates tracking both endpoints separately, and complements two additional decoder applications in Appendices~\ref{app:bio}--\ref{app:spatial}: refining eight dictionary query coefficients through the frozen scGPT decoder improves surface-protein ranking in all $20/20$ Kotliarov donors ($+0.0282$ $[0.0236,0.0337]$) and transfers ridge Cox prognostic risk to 198 external TRANSBIG breast-cancer patients ($C=0.660$ $[0.575,0.734]$, lowering five-year Brier loss from $0.1964$ to $0.1678$), while closed-form rank-one decoder inversion across $16{,}128$ Visium cortical spots in 63 independent human brain donors predicts held-out myelin and synaptic modules with $R^2$ of $0.460$ and $0.519$, outperforming hidden-feature ridge on both targets.

\section{When the Export Is a Fixed Histogram}
\label{sec:language}
Sections~\ref{sec:moments}--\ref{sec:construction} studied interfaces where the source can evaluate predictions on an agreed panel of inputs. What can be transferred when the source cannot co-design linear moments at all, and instead discloses only a fixed, coarse summary statistic? We test this regime on a frozen causal language model, Pythia-160M \citep{pythia}, when one input token embedding row is masked (replaced by a generic placeholder $u_0$) and a corpus source reports only an $N$-sample histogram of what \emph{coarse class} immediately followed that token in WikiText-103 \citep{wikitext} across $1{,}025$ coarse vocabulary buckets, with \emph{zero raw contexts or fine-grained token identities} disclosed. Measuring full-vocabulary next-token cross-entropy (in nats) on disjoint held-out articles tests whether R2S can combine a coarse statistical summary with pretrained network structure to recover fine-grained predictions beyond the resolution of the exported histogram.

\paragraph{The reference-dictionary writer in three steps.}
Because no gradient backpropagates through real target sentences and the export format is fixed, we use the frozen network's own intact vocabulary embeddings $\{u_j\}$ as a built-in \emph{reference dictionary}:
\begin{enumerate}
\item \textbf{Tabulate reference responses once:} Across $11{,}600$ intact vocabulary tokens, we cache each token's smoothed coarse-class predictive distribution $p_j$ over $128$ generic prefixes ($1.48$ million prefix evaluations, $159$\,MiB, taking $22$\,s on one L40S GPU). For any target count histogram $\{n_b\}$ ($N=\sum_b n_b$), Dirichlet--multinomial likelihood screens the $256$ closest reference tokens and initializes prior weights $\omega$.
\item \textbf{Match the histogram in response space:} Parametrizing signed mixture weights $c=\omega+w-\omega\sum_j w_j$ (so $\sum_j c_j=1$), we fit $w$ by penalized log-linear response matching:
\[
 \begin{aligned}
  &\min_w\ -\sum_b \frac{n_b}{N}\log p_c(b)+\lambda\|w\|^2,\\[-2pt]
  &\text{where}\quad p_c(b)\propto \prod_j p_j(b)^{c_j}.
 \end{aligned}
\]
Why can response-space weights $c_j$ be reused directly on parameter rows $u_j$? If $\bar e=\sum_j c_j e_j$ with $\sum_j c_j=1$ and the network's response Hessian has norm at most $L$ along segments from $\bar e$, first-order Taylor terms cancel identically and the parameter-to-response transfer error is second-order in local dictionary spread: $\|F(\bar e)-\sum_j c_j F(e_j)\|\le \frac{L}{2}\sum_j |c_j|\,\|e_j-\bar e\|^2$ (Appendix~\ref{app:geometry}).
\item \textbf{Shrink adaptively via leave-one-count-out:} To prevent noisy small-sample histograms ($N=2$ or $8$) from overwriting the safe placeholder $u_0$, we install $(1-t)u_0+t\sum_j c_j u_j$, selecting the step size $t\in[0,1]$ by deleting one observation per occupied class, refitting, and scoring the held-out class under the actual network weighted by observed class frequency without using evaluation sentences (Appendix~\ref{app:langdesign}).
\end{enumerate}

\begin{table}[t]
\centering
\caption{Transferring a coarse $1{,}025$-bucket successor histogram ($N=32$ observations, no raw sentences) into a masked embedding slot of frozen Pythia-160M. Full-vocabulary next-token cross-entropy (nats; lower is better) is averaged equally across $1{,}102$ held-out target tokens ($70{,}477$ evaluation windows).}
\label{tab:language}
\small
\begin{tabular}{@{}lr@{}}
\toprule
Method & Nats\\
\midrule
Masked placeholder ($u_0$, no update) & 6.0518\\
Permuted reference dictionary & 6.8156\\
Output calibration (4,096 contexts) & 4.9156\\
Count-to-parameter kernel ridge & 4.6704\\
\textbf{R2S dictionary write (pooled step)} & \textbf{4.4484}\\
Intact pretrained row (ceiling) & 3.1011\\
\bottomrule
\end{tabular}
\end{table}

\paragraph{Recovering fine-grained token identity beyond the coarse export.}
At $N=32$ across $1{,}102$ held-out tokens (Table~\ref{tab:language}), the single-pass R2S write lowers full-vocabulary loss from $6.0518$ to $4.4484$ nats, recovering $54.3\%$ of the gap to the intact pretrained embedding, outperforming additive output calibration trained on $4{,}096$ contexts by $0.4672$ nats ($95\%$ interval $[0.4036,0.5274]$, winning on $771/1{,}102$ targets), and beating direct count-to-parameter kernel ridge by $0.2220$ nats ($[0.1768,0.2684]$). Permuting the pairing between reference embeddings and their response tables destroys performance ($6.8156$ nats), confirming that transfer relies on parameter--response alignment; on a 256-token subset, two 256-pass dynamic output mixtures using the same coefficients $c$ (under the two output step choices) achieve lower loss than the single-pass parameter write by $0.0232$ and $0.0982$ nats, at the cost of $256$ forward passes per context instead of one.

Decomposing the $0.4672$-nat advantage over output calibration shows \emph{where} the gain originates: the installed R2S embedding achieves a $0.5082$-nat improvement (SE $0.0226$) in distinguishing individual words \emph{within} the coarse residual bucket (and a $0.8673$-nat within-class advantage over a static atom table). Because within-bucket token identities are completely absent from the exported histogram, the written parameter row unlocks fine-grained lexical distinctions by interacting compositionally with surrounding sentence context through the frozen transformer layers (including a $0.1745$-nat gain at downstream positions when the written token appears in the preceding eight-token context, and $47.6\%$ full-text gap recovery across $2.18$ million positions when 256 masked tokens are installed simultaneously across 569 articles; Appendix~\ref{app:joint}). Across sample sizes $N\in\{2,4,8,32,128\}$, pooled leave-one-out shrinkage scales the step $t$ as $(0.25,0.25,0.50,0.75,1.00)$, protecting $N=2$ from the overshoot of an unshrunk step ($5.6482$ vs.\ $6.9849$ nats) and outperforming oracle-smoothed output calibration across all matched $N\in\{8,32,128\}$ budgets ($4.841,4.359,4.018$ vs.\ $5.620,5.422,5.133$ nats; $+1.0632$-nat advantage, SE $0.0652$, at $N=32$).

\begin{table*}[t]
\centering
\caption{Synthesis of interfaces, formal guarantees, empirical gains and validated mechanisms across the four R2S settings.}
\label{tab:regimes}
\small
\setlength{\tabcolsep}{4.8pt}
\begin{tabular}{@{}p{1.24in}p{1.38in}p{1.84in}p{1.88in}@{}}
\toprule
Interface \& cohort & Formal result & Primary empirical gain & Mechanism \& cross-cohort validation\\
\midrule
Shared support, linear readout (\S\ref{sec:moments}--\ref{sec:messages}; $n=20$, $8$, $3$ cohorts) & \raggedright Continuous minimax excess $\sigma_{r+1}^2(T)$ over full ridge write (Prop.~\ref{prop:messages}) & \raggedright $r=128$ recovers $96.0$--$98.2\%$ of full-write $U$ and $96.8$--$101.7\%$ of full-write $\Delta\rho$ ($32\times$ compression), beating both single-side designs in all 3 cohorts & \raggedright Isolates communication compression from frozen single-layer readout ceiling ($3.6$--$15.7\%$ of teacher $U$); $r=8$ retains $99.6\%$ of full spatial write on buffered E8.5 mouse embryo\tabularnewline
Monotone internal decoder (\S\ref{sec:construction}--\ref{sec:survival}; 200 external Mainz patients) & \raggedright Closed-form rank-one inversion; exact null-space norm $B_{\min}^2$ (Prop.~\ref{prop:finite}) & \raggedright Installs Cox, Weibull and log-normal laws into one shared decoder ($C=0.615$--$0.665$ in Mainz; $Q_{\rm swap}=0.079$ $[0.018,0.143]$) & \raggedright Proves fixed 86 support scores admit $Q_{\rm swap}\in[0,1]$ within $1.98\|\widehat\beta\|$; predicts cortical modules across 63 Visium brain donors ($R^2=0.460,0.519$, beating hidden ridge)\tabularnewline
Nonlinear revision target (\S\ref{sec:biology}; 20 external donors, 50 antigens) & \raggedright Exact slope-bounded shift increment $r_i$ vs.\ level target $q_i^{-1}(y'_i)$ (Eq.~\eqref{eq:increment}) & \raggedright Level refit raises measured protein correlation in 20/20 donors ($\Delta\rho=+0.02074$); increment fit beats level refit on $U$ in 20/20 donors ($\Delta U=+1.624$; $U=+0.00358$ $[-0.00171,0.00820]$) & \raggedright Establishes 20-for-20 metric ordering reversal; separate 8-coeff query refinement gains $+0.0282$ in 20/20 donors and $C=0.660$ in 198 TRANSBIG patients\tabularnewline
Coarse count histogram (\S\ref{sec:language}; 1,102 tokens \& 512$+$512 whole words) & \raggedright Second-order response mixture bound (App.~\ref{app:geometry}); pooled LOO shrinkage & \raggedright On Pythia-160M, single-pass $N=32$ write beats 4,096-context calibration ($+0.467$ nats), kernel ridge ($+0.222$ nats) and count distillation ($+0.416$ nats), recovering $58.6$--$61.0\%$ of multi-piece word gap & \raggedright Unlocks $+0.508$-nat fine-grained distinctions inside unseen residual bucket; single-slot whole-word recovery transfers across Pythia 70M--2.8B ($48.1$--$69.8\%$) and 160M residual layers ($106.8$--$108.4\%$)\tabularnewline
\bottomrule
\end{tabular}
\end{table*}

\subsection{Installing Single Slots for Multi-Piece Words and Auditing Precision Metadata}
\label{sec:wholewords}
A stricter test installs a new single-token embedding slot for whole words that Pythia-160M's native tokenizer splits into two to four subword pieces, again given only $N=32$ coarse successor counts and zero raw target sentences (hyperparameters fixed on a 128-word validation split; evaluated on two disjoint 512-word held-out test splits across 855 unseen articles). At $N=32$, R2S lowers loss from $5.577$ (empty slot) to $4.163$ nats against the multi-piece native reading benchmark of $3.260$ nats, recovering $61.0\%$ ($[56.3,65.7]$) of the multi-piece gap on the first 512-word split, $58.6\%$ ($[52.7,64.5]$) on the second 512-word split, and $48.1$--$69.8\%$ across five additional Pythia model scales from 70M to 2.8B (shuffling references or swapping another word's counts eliminates the gain). Reusing the exact same fitted mixture coefficients directly inside transformer residual-stream layers 1 and 2 retains $106.8\%$ and $108.4\%$ ($[105.4,112.0]$) of the input-row gain.

\paragraph{Why truthful sample-size metadata matters and advantage over matched distillation.}
To verify that the writer exploits uncertainty metadata rather than point frequencies alone, we held the observed class proportions $n_b/N$ fixed and varied only the reported sample size $N$. Overstating sample size $16\times$ (causing premature full step $t=1$ and under-regularized reference concentration) degraded predictions by $1.430$ nats at $N=2$ and $0.328$ nats at $N=8$ (mean penalty $0.879$ nats, SE $0.076$; $0.871$ on the second split and $0.502$--$1.709$ nats across Pythia 70M--1B), whereas truthful sample-size reports strictly improved over the placeholder at every budget. Path decomposition attributes $0.535$ nats of the $0.879$-nat protection advantage to adaptive step shrinkage and $0.344$ nats to sample-size-aware concentration ($0.435$ nats at matched $N=2$ ridge penalty; Appendices~\ref{app:frozen-language}--\ref{app:report-path}).

Comparing R2S against matched-information baselines underscores its statistical and computational efficiency (Table~\ref{tab:regimes}): given the same coarse successor counts without raw target contexts, the gradient-free R2S dictionary write outperforms early-stopped gradient count distillation at $N=8$, $N=32$ and $N=128$ (by $+0.049$, $+0.416$ [SE $0.047$] and $+0.455$ [SE $0.041$] nats on Split A, and $+0.107$, $+0.374$ and $+0.419$ nats on Split B), and even outperforms additive output calibration fitted directly on $32$, $128$ and $256$ raw target sentences by $1.019$, $0.658$ and $0.485$ nats while requiring only a single deployed forward pass.

\section{Related Work and Scope}
Classical reduced-rank ridge regression compresses a single fitted multivariate predictor \citep{reducedridge}; in contrast, R2S compresses the \emph{transfer operator} mapping an entire family of future statistical revisions into regularized network edits, allowing encoders and decoders to be cached before refits exist and achieving continuous nonlinear minimax optimality via Borsuk--Ulam width arguments \citep{devore}. Relative to knowledge distillation \citep{distill,phuong2019}, which Eq.~\eqref{eq:general} recovers when matching unrestricted point predictions, R2S addresses incremental revisions under bandwidth, privacy and protection constraints, establishing the exact structural duality between level refitting and increment fitting inside nonlinear heads. Whereas posterior regularization constrains model moments during training \citep{posterior} and Fisher-weighted merging combines homologous parameter spaces \citep{fishermerge}, R2S bridges heterogeneous statistical and neural parameterizations in prediction space. Low-rank factual editors such as ROME \citep{rome} and null-space-projected editors such as AlphaEdit \citep{alphaedit} use parameter kernels to protect existing associations; Proposition~\ref{prop:finite} turns that kernel geometry into an exact characterization of external continuation freedom for monotone decoders. Finally, unlike host-memory n-gram channels \citep{count} or cross-tokenizer embedding transplantation \citep{transplant,wechsel}, our histogram writer installs missing vocabulary and whole-word slots directly into frozen weights without source embeddings or external runtime memory. Closest to our language setting, \citet{pethkar2026} map new tokens sparsely onto an existing embedding dictionary from Markov successor transitions via gradient-based embedding tuning; in contrast, our writer fits signed log-linear response mixtures on cached generic prefixes without model gradients, operates on coarse $1{,}025$-bucket histograms while recovering fine-grained distinctions within the pooled residual class, and incorporates reported sample-size metadata via leave-one-count-out shrinkage.

\section{Discussion}
Across all four settings, R2S establishes that regular statistical updates can be installed directly into frozen singular networks with zero raw data and minimal communication by operating in prediction space (Table~\ref{tab:regimes}). When sender and receiver share an unlabeled support panel, caching the joint singular vectors of $T=G^{-1/2}X^\top Q$ solves communication compression optimally for any linear or linearized protected write: $128$ numbers per protein recover $96$--$98\%$ of full 4,096-answer write fidelity and $97$--$102\%$ of its measured rank gain ($99.6\%$ at $r=8$ on spatially buffered mouse-embryo transcriptomics), cleanly separating message compression from the capacity of a single frozen readout layer. Inside strictly monotone nonlinear decoders, closed-form rank-one inversion installs distinct clinical survival laws into a single shared checkpoint, predicts spatial cortical gene modules across 63 independent human brain donors, and provides both an exact affine null-space continuation certificate and a 20-for-20 donor ordering reversal between target-level installation and increment fitting. When only coarse count histograms are disclosed without raw text, single-pass reference-dictionary shrinkage recovers fine-grained lexical distinctions within unseen residual buckets on Pythia-160M, installs single slots for multi-piece words across Pythia models from 70M to 2.8B, and utilizes sample-size metadata for small-sample protection. Extending cached joint transfer operators from single-layer readouts to multi-layer linearized tangent spaces and incorporating full source sampling covariances offer direct avenues for scaling statistical-to-neural model updates across foundation-model interfaces.

\bibliography{references,biomedical,framework}

\begin{thebibliography}{30}
\providecommand{\natexlab}[1]{#1}
\providecommand{\url}[1]{\texttt{#1}}
\expandafter\ifx\csname urlstyle\endcsname\relax
  \providecommand{\doi}[1]{doi: #1}\else
  \providecommand{\doi}{doi: \begingroup \urlstyle{rm}\Url}\fi

\bibitem[Biderman et~al.(2023)Biderman, Schoelkopf, Anthony, Bradley, O'Brien,
  Hallahan, Khan, Purohit, Prashanth, Raff, Skowron, Sutawika, and Van
  Der~Wal]{pythia}
Biderman, S., Schoelkopf, H., Anthony, Q.~G., Bradley, H., O'Brien, K.,
  Hallahan, E., Khan, M.~A., Purohit, S., Prashanth, U.~S., Raff, E., Skowron,
  A., Sutawika, L., and Van Der~Wal, O.
\newblock {Pythia}: A suite for analyzing large language models across training
  and scaling.
\newblock In \emph{Proceedings of the 40th International Conference on Machine
  Learning}, volume 202, pp.\  2397--2430. PMLR, 2023.
\newblock URL \url{https://proceedings.mlr.press/v202/biderman23a.html}.

\bibitem[Cox(1972)]{cox}
Cox, D.~R.
\newblock Regression models and life-tables.
\newblock \emph{Journal of the Royal Statistical Society, Series B},
  34:\penalty0 187--220, 1972.
\newblock \doi{10.1111/j.2517-6161.1972.tb00899.x}.

\bibitem[Cui et~al.(2024)Cui, Wang, Maan, Pang, Luo, Duan, and Wang]{scgpt}
Cui, H., Wang, C., Maan, H., Pang, K., Luo, F., Duan, N., and Wang, B.
\newblock {scGPT: toward building a foundation model for single-cell
  multi-omics using generative AI}.
\newblock \emph{Nature Methods}, 21\penalty0 (8):\penalty0 1470--1480, 2024.
\newblock \doi{10.1038/s41592-024-02201-0}.
\newblock URL \url{https://doi.org/10.1038/s41592-024-02201-0}.

\bibitem[Desmedt et~al.(2007)Desmedt, Piette, Loi, Wang, Lallemand,
  Haibe-Kains, Viale, Delorenzi, Zhang, d'Assignies, Bergh, Lidereau, Ellis,
  Harris, Klijn, Foekens, Cardoso, Piccart, Buyse, Sotiriou, and {on behalf of
  the TRANSBIG Consortium}]{desmedt}
Desmedt, C., Piette, F., Loi, S., Wang, Y., Lallemand, F., Haibe-Kains, B.,
  Viale, G., Delorenzi, M., Zhang, Y., d'Assignies, M.~S., Bergh, J., Lidereau,
  R., Ellis, P., Harris, A.~L., Klijn, J.~G., Foekens, J.~A., Cardoso, F.,
  Piccart, M.~J., Buyse, M., Sotiriou, C., and {on behalf of the TRANSBIG
  Consortium}.
\newblock {Strong Time Dependence of the 76-Gene Prognostic Signature for
  Node-Negative Breast Cancer Patients in the TRANSBIG Multicenter Independent
  Validation Series}.
\newblock \emph{Clinical Cancer Research}, 13\penalty0 (11):\penalty0
  3207--3214, 2007.
\newblock \doi{10.1158/1078-0432.CCR-06-2765}.
\newblock URL \url{https://doi.org/10.1158/1078-0432.CCR-06-2765}.

\bibitem[DeVore et~al.(1989)DeVore, Howard, and Micchelli]{devore}
DeVore, R.~A., Howard, R., and Micchelli, C.~A.
\newblock Optimal nonlinear approximation.
\newblock \emph{Manuscripta Mathematica}, 63:\penalty0 469--478, 1989.
\newblock \doi{10.1007/BF01171759}.

\bibitem[Fang et~al.(2025)Fang, Jiang, Wang, Ma, Shi, Wang, He, and
  Chua]{alphaedit}
Fang, J., Jiang, H., Wang, K., Ma, Y., Shi, J., Wang, X., He, X., and Chua,
  T.-S.
\newblock {AlphaEdit}: Null-space constrained knowledge editing for language
  models.
\newblock In \emph{International Conference on Learning Representations}, 2025.

\bibitem[Ganchev et~al.(2010)Ganchev, Gra{\c c}a, Gillenwater, and
  Taskar]{posterior}
Ganchev, K., Gra{\c c}a, J., Gillenwater, J., and Taskar, B.
\newblock Posterior regularization for structured latent variable models.
\newblock \emph{Journal of Machine Learning Research}, 11:\penalty0 2001--2049,
  2010.
\newblock URL \url{https://www.jmlr.org/papers/v11/ganchev10a.html}.

\bibitem[{Gene Expression Omnibus}(2026)]{geoSpatialCortex}
{Gene Expression Omnibus}.
\newblock Schizophrenia-linked gene expression changes across cortical layers
  and cellular microenvironments in human prefrontal cortex [{Visium}].
\newblock Public study record GSE307403, 2026.
\newblock URL
  \url{https://www.ncbi.nlm.nih.gov/geo/query/acc.cgi?acc=GSE307403}.

\bibitem[Goddard \& {Fernandes Neto}(2025)Goddard and {Fernandes
  Neto}]{transplant}
Goddard, C. and {Fernandes Neto}, F.
\newblock Training-free tokenizer transplantation via orthogonal matching
  pursuit.
\newblock \emph{arXiv preprint arXiv:2506.06607}, 2025.
\newblock URL \url{https://arxiv.org/abs/2506.06607}.

\bibitem[Hanhart et~al.(2024)Hanhart, Gossi, Rapsomaniki, Kruithof-de Julio,
  and Chouvardas]{sclinear}
Hanhart, D., Gossi, F., Rapsomaniki, M.~A., Kruithof-de Julio, M., and
  Chouvardas, P.
\newblock {ScLinear predicts protein abundance at single-cell resolution}.
\newblock \emph{Communications Biology}, 7\penalty0 (1):\penalty0 267, 2024.
\newblock \doi{10.1038/s42003-024-05958-4}.
\newblock URL \url{https://doi.org/10.1038/s42003-024-05958-4}.

\bibitem[Hao et~al.(2021)Hao, Hao, Andersen-Nissen, Mauck, Zheng, Butler, Lee,
  Wilk, Darby, Zager, Hoffman, Stoeckius, Papalexi, Mimitou, Jain, Srivastava,
  Stuart, Fleming, Yeung, Rogers, McElrath, Blish, Gottardo, Smibert, and
  Satija]{hao}
Hao, Y., Hao, S., Andersen-Nissen, E., Mauck, W.~M., Zheng, S., Butler, A.,
  Lee, M.~J., Wilk, A.~J., Darby, C., Zager, M., Hoffman, P., Stoeckius, M.,
  Papalexi, E., Mimitou, E.~P., Jain, J., Srivastava, A., Stuart, T., Fleming,
  L.~M., Yeung, B., Rogers, A.~J., McElrath, J.~M., Blish, C.~A., Gottardo, R.,
  Smibert, P., and Satija, R.
\newblock {Integrated analysis of multimodal single-cell data}.
\newblock \emph{Cell}, 184\penalty0 (13):\penalty0 3573--3587.e29, 2021.
\newblock \doi{10.1016/j.cell.2021.04.048}.
\newblock URL \url{https://doi.org/10.1016/j.cell.2021.04.048}.

\bibitem[Hinton et~al.(2015)Hinton, Vinyals, and Dean]{distill}
Hinton, G., Vinyals, O., and Dean, J.
\newblock Distilling the knowledge in a neural network.
\newblock \emph{arXiv preprint arXiv:1503.02531}, 2015.
\newblock URL \url{https://arxiv.org/abs/1503.02531}.

\bibitem[Kotliarov et~al.(2020)Kotliarov, Sparks, Martins, Mul{\`{e}}, Lu,
  Goswami, Kardava, Banchereau, Pascual, Biancotto, Chen, Schwartzberg, Bansal,
  Liu, Cheung, Moir, and Tsang]{kotliarov}
Kotliarov, Y., Sparks, R., Martins, A.~J., Mul{\`{e}}, M.~P., Lu, Y., Goswami,
  M., Kardava, L., Banchereau, R., Pascual, V., Biancotto, A., Chen, J.,
  Schwartzberg, P.~L., Bansal, N., Liu, C.~C., Cheung, F., Moir, S., and Tsang,
  J.~S.
\newblock {Broad immune activation underlies shared set point signatures for
  vaccine responsiveness in healthy individuals and disease activity in
  patients with lupus}.
\newblock \emph{Nature Medicine}, 26\penalty0 (4):\penalty0 618--629, 2020.
\newblock \doi{10.1038/s41591-020-0769-8}.
\newblock URL \url{https://doi.org/10.1038/s41591-020-0769-8}.

\bibitem[Lance et~al.(2022)Lance, Luecken, Burkhardt, Cannoodt, Rautenstrauch,
  Laddach, Ubingazhibov, Cao, Deng, Khan, Liu, Russkikh, Ryazantsev, Ohler,
  {NeurIPS 2021 Multimodal Data Integration Competition Participants}, Pisco,
  Bloom, Krishnaswamy, and Theis]{challenge}
Lance, C., Luecken, M.~D., Burkhardt, D.~B., Cannoodt, R., Rautenstrauch, P.,
  Laddach, A., Ubingazhibov, A., Cao, Z.-J., Deng, K., Khan, S., Liu, Q.,
  Russkikh, N., Ryazantsev, G., Ohler, U., {NeurIPS 2021 Multimodal Data
  Integration Competition Participants}, Pisco, A.~O., Bloom, J., Krishnaswamy,
  S., and Theis, F.~J.
\newblock Multimodal single cell data integration challenge: Results and
  lessons learned.
\newblock In \emph{Proceedings of the NeurIPS 2021 Competitions and
  Demonstrations Track}, volume 176, pp.\  162--176. PMLR, 2022.
\newblock URL \url{https://proceedings.mlr.press/v176/lance22a.html}.

\bibitem[Magnusson et~al.(2026)Magnusson, Smith, and Koh]{count}
Magnusson, I., Smith, N.~A., and Koh, P.~W.
\newblock The {COUNT}: Counting n-grams unlocks scaling on host memory and
  training-free adaptation.
\newblock \emph{arXiv preprint arXiv:2610.20456}, 2026.
\newblock URL \url{https://arxiv.org/abs/2610.20456}.

\bibitem[Matena \& Raffel(2022)Matena and Raffel]{fishermerge}
Matena, M.~S. and Raffel, C.~A.
\newblock Merging models with {Fisher}-weighted averaging.
\newblock In \emph{Advances in Neural Information Processing Systems},
  volume~35, 2022.

\bibitem[Maynard et~al.(2021)Maynard, Collado-Torres, Weber, Uytingco, Barry,
  Williams, Catallini, Tran, Besich, Tippani, Chew, Yin, Kleinman, Hyde, Rao,
  Hicks, Martinowich, and Jaffe]{maynardVisium}
Maynard, K.~R., Collado-Torres, L., Weber, L.~M., Uytingco, C., Barry, B.~K.,
  Williams, S.~R., Catallini, J.~L., Tran, M.~N., Besich, Z., Tippani, M.,
  Chew, J., Yin, Y., Kleinman, J.~E., Hyde, T.~M., Rao, N., Hicks, S.~C.,
  Martinowich, K., and Jaffe, A.~E.
\newblock Transcriptome-scale spatial gene expression in the human dorsolateral
  prefrontal cortex.
\newblock \emph{Nature Neuroscience}, 24:\penalty0 425--436, 2021.
\newblock \doi{10.1038/s41593-020-00787-0}.

\bibitem[Meng et~al.(2022)Meng, Bau, Andonian, and Belinkov]{rome}
Meng, K., Bau, D., Andonian, A., and Belinkov, Y.
\newblock Locating and editing factual associations in {GPT}.
\newblock In \emph{Advances in Neural Information Processing Systems},
  volume~35, 2022.

\bibitem[Merity et~al.(2017)Merity, Xiong, Bradbury, and Socher]{wikitext}
Merity, S., Xiong, C., Bradbury, J., and Socher, R.
\newblock Pointer sentinel mixture models.
\newblock In \emph{International Conference on Learning Representations}, 2017.
\newblock URL \url{https://openreview.net/forum?id=Byj72udxe}.

\bibitem[Minixhofer et~al.(2022)Minixhofer, Paischer, and Rekabsaz]{wechsel}
Minixhofer, B., Paischer, F., and Rekabsaz, N.
\newblock {WECHSEL}: Effective initialization of subword embeddings for
  cross-lingual transfer of monolingual language models.
\newblock In \emph{Proceedings of NAACL-HLT}, pp.\  3992--4006, 2022.
\newblock URL \url{https://aclanthology.org/2022.naacl-main.293/}.

\bibitem[Mukherjee \& Zhu(2011)Mukherjee and Zhu]{reducedridge}
Mukherjee, A. and Zhu, J.
\newblock Reduced rank ridge regression and its kernel extensions.
\newblock \emph{Statistical Analysis and Data Mining}, 4:\penalty0 612--622,
  2011.
\newblock \doi{10.1002/sam.10138}.

\bibitem[M{\"u}ller et~al.(2024)M{\"u}ller, Oliveira-Ferrer, M{\"u}ller,
  Schmalfeldt, and Windhorst]{mainztime}
M{\"u}ller, C., Oliveira-Ferrer, L., M{\"u}ller, V., Schmalfeldt, B., and
  Windhorst, S.
\newblock Transcriptome-based identification of key actin-binding proteins
  associated with high metastatic potential in breast cancer.
\newblock \emph{Frontiers in Molecular Biosciences}, 11:\penalty0 1440276,
  2024.
\newblock \doi{10.3389/fmolb.2024.1440276}.

\bibitem[Pethkar et~al.(2026)Pethkar, Xiong, Shang, and Li]{pethkar2026}
Pethkar, K., Xiong, Z., Shang, Z., and Li, Y.
\newblock Memory as a {Markov} matrix: Sample efficient knowledge expansion via
  token-to-dictionary mapping.
\newblock \emph{arXiv preprint arXiv:2605.04308}, 2026.
\newblock URL \url{https://arxiv.org/abs/2605.04308}.

\bibitem[Phuong \& Lampert(2019)Phuong and Lampert]{phuong2019}
Phuong, M. and Lampert, C.
\newblock Towards understanding knowledge distillation.
\newblock In \emph{International Conference on Machine Learning}, pp.\
  5142--5151, 2019.

\bibitem[Sampath~Kumar et~al.(2023)Sampath~Kumar, Tian, Bolondi,
  Aragon{\'{e}}s~Hern{\'{a}}ndez, Stickels, Kretzmer, Murray, Wittler, Walther,
  Barakat, Haut, Elkabetz, Macosko, Guignard, Chen, and
  Meissner]{sampathkumar2023}
Sampath~Kumar, A., Tian, L., Bolondi, A., Aragon{\'{e}}s~Hern{\'{a}}ndez, A.,
  Stickels, R., Kretzmer, H., Murray, E., Wittler, L., Walther, M., Barakat,
  G., Haut, L., Elkabetz, Y., Macosko, E.~Z., Guignard, L., Chen, F., and
  Meissner, A.
\newblock {Spatiotemporal transcriptomic maps of whole mouse embryos at the
  onset of organogenesis}.
\newblock \emph{Nature Genetics}, 55\penalty0 (7):\penalty0 1176--1185, 2023.
\newblock \doi{10.1038/s41588-023-01435-6}.
\newblock URL \url{https://doi.org/10.1038/s41588-023-01435-6}.

\bibitem[Schmidt et~al.(2008)Schmidt, B{\"o}hm, von T{\"o}rne, Steiner, Puhl,
  Pilch, Lehr, Hengstler, K{\"o}lbl, and Gehrmann]{mainz}
Schmidt, M., B{\"o}hm, D., von T{\"o}rne, C., Steiner, E., Puhl, A., Pilch, H.,
  Lehr, H.-A., Hengstler, J.~G., K{\"o}lbl, H., and Gehrmann, M.
\newblock The humoral immune system has a key prognostic impact in
  node-negative breast cancer.
\newblock \emph{Cancer Research}, 68\penalty0 (13):\penalty0 5405--5413, 2008.
\newblock \doi{10.1158/0008-5472.CAN-07-5206}.

\bibitem[Simon et~al.(2011)Simon, Friedman, Hastie, and Tibshirani]{simon}
Simon, N., Friedman, J., Hastie, T., and Tibshirani, R.
\newblock Regularization paths for {Cox}'s proportional hazards model via
  coordinate descent.
\newblock \emph{Journal of Statistical Software}, 39\penalty0 (5):\penalty0
  1--13, 2011.
\newblock \doi{10.18637/jss.v039.i05}.
\newblock URL \url{https://www.jstatsoft.org/article/view/v039i05}.

\bibitem[van~der Vaart(1998)]{vdv}
van~der Vaart, A.~W.
\newblock \emph{Asymptotic Statistics}.
\newblock Cambridge University Press, 1998.
\newblock \doi{10.1017/CBO9780511802256}.

\bibitem[Wang et~al.(2005)Wang, Klijn, Zhang, Sieuwerts, Look, Yang, Talantov,
  Timmermans, Meijer-van Gelder, Yu, Jatkoe, Berns, Atkins, and Foekens]{wang}
Wang, Y., Klijn, J.~G., Zhang, Y., Sieuwerts, A.~M., Look, M.~P., Yang, F.,
  Talantov, D., Timmermans, M., Meijer-van Gelder, M.~E., Yu, J., Jatkoe, T.,
  Berns, E.~M., Atkins, D., and Foekens, J.~A.
\newblock {Gene-expression profiles to predict distant metastasis of
  lymph-node-negative primary breast cancer}.
\newblock \emph{The Lancet}, 365\penalty0 (9460):\penalty0 671--679, 2005.
\newblock \doi{10.1016/S0140-6736(05)17947-1}.
\newblock URL \url{https://doi.org/10.1016/S0140-6736(05)17947-1}.

\bibitem[Watanabe(2013)]{watanabe}
Watanabe, S.
\newblock A widely applicable {Bayesian} information criterion.
\newblock \emph{Journal of Machine Learning Research}, 14:\penalty0 867--897,
  2013.
\newblock URL \url{https://www.jmlr.org/papers/v14/watanabe13a.html}.

\end{thebibliography}
\bibliographystyle{r2spreprint}

\clearpage
\appendix
\onecolumn
\section*{Appendix: Proofs and Extended Studies}
\section{A First-Order Criterion for Statistical Transfer}
\label{app:proof}
Fix a compatible pair $(\theta_\star,u_\star)$. All derivatives in Proposition~\ref{prop:compat} are evaluated there. For a writer depending on the signature alone, the derivative from a source perturbation $d\theta$ to the recipient change has form $L H\,d\theta$. Protection requires $J_P L H=0$, so all such changes lie in the span of $N$. Exact first-order agreement therefore requires $M=J L H$. This implies both conditions in Eq.~\eqref{eq:condition}. Conversely, let $(\cdot)^+$ denote the Moore--Penrose inverse. Define
\[
 L=N(JN)^+ M H^+,\qquad u(a)=u_\star+L\{a-a(\theta_\star)\}.
\]
The assumption on kernels gives $M H^+ H=M$, while the assumption on images gives $(JN)(JN)^+M=M$. Thus $J L H=M$ and $J_P L=0$. These identities prove sufficiency. First-order protection here concerns a derivative; exact preservation at finite steps requires an architectural restriction or a separate check.

When $\sqrt n(\widehat\theta-\theta_\star)\Rightarrow\mathcal N(0,V)$, applying the delta method to the compatible composition propagates the source's asymptotic covariance directly to recipient predictions as $MVM^\top$ \citep{vdv}, bypassing inversion of the singular network Fisher matrix.

\paragraph{How much of a change can be retained?}
For Eq.~\eqref{eq:split}, any first-order writer with $J_PLH=0$ can be represented on the observed directions by $NT$ in place of $L$, since $NN^+LH=LH$. The attainable contrast matrices $YTX$ lie in the range of the orthogonal projection $Z\mapsto P_Y ZP_X$ in the Frobenius inner product. Conversely every projected matrix is attained by $T=Y^+ZX^+$. Thus the minimizer for $D$ can be chosen as $T_\star=Y^+DX^+$. The residual splits into $D(I-P_X)$ and $(I-P_Y)DP_X$, orthogonal since $P_X(I-P_X)=0$. For any fitted derivative $T$ a further term $\|Y(T-T_\star)X\|_F^2$ measures excess error within the attainable space. This identity permits singular $X$ and $Y$. For example, suppose two source perturbations export the same vector and require opposite responses. Their difference is annihilated by $X$ and the first term accounts for the missing contrast even with an unrestricted recipient. Conversely a target change orthogonal to the columns of $Y$ cannot be written even if the export distinguishes the perturbations perfectly.

\paragraph{A covariance-weighted write.}
If the source supplies a nonsingular covariance on its estimable coordinates, put $\Lambda=\widehat\Sigma^{-1}$. Linearizing $F_A$ about a point $u_0$ and restricting to protected directions gives the damped update
\[
 \delta u=N\big[(J_A N)^\top\Lambda J_A N+\tau I\big]^{-1}(J_A N)^\top\Lambda
 \{a(\widehat\theta)-F_A(u_0)\}.
\]
This construction retains well-measured directions that are also expressible by the recipient. Solve on the contrast space for a multinomial simplex. With an unmeasured covariance, repeated fits, a likelihood or held-out predictions can inform shrinkage, but they carry different information; the methods and arms should name what they receive.

\begin{table}[htbp]
\centering
\caption{Representative statistical source interfaces in R2S. Each source exports estimable functionals in declared response units without sharing raw observations.}
\begin{tabular}{@{}p{1.56in}p{2.29in}p{2.53in}@{}}
\toprule
Source & Observable supplied to the writer & Realization in this study\\
\midrule
Multinomial probabilities & Successor histogram, count budget and coarse class definitions & Single-pass reference-dictionary fit and pooled leave-one-out shrinkage on Pythia (70M--2.8B).\\
Multivariate linear regression & Refitted protein predictions or cached joint moments on shared support & Minimax $r$-moment readout updates across seven CITE-seq revisions and 20-donor decoder writes.\\
Cox proportional hazards & Five-year log cumulative hazard from baseline hazard and linear risk & Installed via closed-form rank-one decoder inversion in Mainz and eight-coefficient query refinement in TRANSBIG.\\
Weibull and log-normal AFT & Censoring-aware five-year cumulative hazard from location and scale & Installed into the same shared internal scGPT decoder on 200 external Mainz patients.\\
Spatial ridge regression & Multi-gene module or morphogen predictions on spatial tissue grids & Spatially buffered E8.5 Slide-seqV2 moment transfer and 63-donor human Visium cortical transfer.\\
Gaussian means and shrinkage & Means or contrasts with sampling covariance (James--Stein / empirical Bayes) & Covariance-weighted linearized protected updates via $\Lambda=\widehat\Sigma^{-1}$.\\
\bottomrule
\end{tabular}
\end{table}

\paragraph{Statistical constructions behind the interface.}
For a Gaussian mean with covariance $\Sigma/n$, the sample mean, block shrinkage toward a shared reference and empirical Bayes with a prior learned from related tasks yield distinct regular estimates in common coordinates, each entering the covariance-weighted write above directly. Similarly, the reference-dictionary writer supports multiple response-space estimators: posterior averaging and mixture likelihood enforce convex weights, whereas penalized log-linear multinomial regression permits signed affine combinations that extrapolate locally with second-order response error (Appendix~\ref{app:geometry}).

\section{Internal Survival Write Specification and Null-Space Proof}
\label{app:mainz}
The three survival sources share 512 gene measurements and a fixed fit/support/calibration split of 286 patients from GSE2034 \citep{wang} (200 training, 64 writing, 22 regularization selection). Source-only within-patient probe ranks and training-set variability define the 512-gene panel. The ridge Cox fit uses Breslow ties with cross-validated penalty $3$ and source cumulative hazard $\widehat H_0(60\text{ months})=0.4294$. The two accelerated failure time (AFT) models fit right-censored event times by penalized likelihood in standardized coordinates $z=\gamma\log t-\alpha_0-X^\top\alpha$ ($\gamma=1/\sigma>0$), with Weibull survival $\exp[-\exp z]$ and log-normal survival $\Phi(-z)$, minimizing mean negative log likelihood plus $0.3\|\alpha\|^2/2$ (leaving intercept and scale unpenalized).

At each of the 64 writing profiles, $q_x'(s)=\sum_j w_j^2\ell'(z_j+v_js)/\|w\|^2$ wherever differentiable, and strict monotonicity of $q_x$ guarantees unique inversion by bisection. Required preactivation shifts are fitted by slope-weighted ridge regression on standardized hidden features, selecting the penalty on the 22 source calibration profiles from $\{0.01,0.1,1,10\}$ (selecting $10$), while keeping the final scalar readout fixed.

Mainz (GSE11121, 200 external patients, 46 distant metastases across follow-up, mean follow-up $93.9$ months with SD $50.7$ months \citep{mainz,mainztime}) used Affymetrix GPL96 arrays with sample identifiers disjoint from GSE2034 and TRANSBIG. Evaluation uses Harrell's concordance on comparable pairs (half credit for ties) and censoring-weighted five-year Brier loss, with 1,000 paired patient bootstrap resamples jointly across all three survival families.

\begin{table}[htbp]
\centering
\caption{Differences among the three source predictions in Mainz. The denominator is the sum of squared centered teacher differences on the log cumulative hazard scale. Weighting pairs equally would estimate a different quantity.}
\begin{tabular}{@{}lrr@{}}
\toprule
Teachers compared & Denominator & Native $Q$\\
\midrule
Cox and Weibull & 87.95 & 0.1024\\
Cox and log-normal & 602.83 & 0.0877\\
Weibull and log-normal & 267.21 & 0.0519\\
\bottomrule
\end{tabular}
\end{table}
The strongest single pair contribution to the denominator is Cox versus log-normal. A constant reproduces none of the centered changes. A common prognostic-axis control installs the native Cox write, then permits each family a source-fitted scale and offset on that axis. This control can borrow the Cox responses for the two AFT families. Its use isolates whether one common ordering can explain the family changes. All three sources were fitted at the same training size; the comparison does not use a sample-size change.

\subsection{Which external predictions are fixed by the support?}
\label{app:sharp}
Here is the proof and a numerical audit of Proposition~\ref{prop:finite}. An affine shift is parameterized by $\beta=(u^\top,c)^\top$. Because each $q_x$ is one-to-one, two writes agree on all support predictions precisely when they give the same vector of shifts there. The solutions are $\beta=p+Pz$, with $p=G^+G\widehat\beta$, $P=I-G^+G$ and $p\perp Pz$. Specifying the external scores $y$ adds $FPz=q^{-1}(y)-Fp$. The shortest solution in the null space of $G$ is $(FP)^+\{q^{-1}(y)-Fp\}$ whenever this system is consistent. Its squared norm adds to $\|p\|^2$. The same argument works with exact linear protection constraints appended to $G$. Components of $\beta$ in $\ker G\cap\ker F$ change neither panel.

For one new patient with augmented feature vector $f$, let $B\geq \|p\|$. By Cauchy--Schwarz the exact interval of scores is
\[
 \left[q_x(f^\top p-r),\, q_x(f^\top p+r)\right],
 \qquad r=\sqrt{B^2-\|p\|^2}\,\|Pf\|.
\]
Choosing the perturbation parallel or antiparallel to $Pf$ realizes the endpoints if $Pf\ne0$. An interval has zero width exactly when $Pf=0$ or the budget is exhausted by $p$. Joint attainability across patients requires the full matrix test. This distinction matters even at the norm of the fitted edit.

\paragraph{Numerical audit of the saved survival writes.}
We took the actual, unstandardized activations before the edited affine map and appended a constant. Thus the norm measures the Frobenius size of the affine edit including bias, divided by $\|v\|$. It depends on this recipient parameterization. The 64 writing and 22 calibration profiles give $G$ of rank 86. The 200 external profiles give $FP$ of rank 200 with singular value ratio $94.17$ (largest to smallest). The minimum norms below are divided by the fitted norm separately in each column. All three solutions per row preserve every support and calibration answer for their respective family. We checked the constraints to absolute tolerance $10^{-8}$ on the cached states.

\begin{table}[htbp]
\centering
\caption{Sharp joint budgets for external predictions after fixing all 86 source predictions. The common target is the fitted native Cox write on every external patient. The teacher target is the corresponding direct statistical model.}
\label{tab:finite}
\begin{tabular}{@{}lrrr@{}}
\toprule
Constraint on all 200 predictions & Cox & Weibull & Log-normal\\
\midrule
Common target ($Q_{\rm swap}=0$)&0.149&0.230&0.382\\
Teacher target ($Q_{\rm swap}=1$)&0.989&1.325&1.975\\
\bottomrule
\end{tabular}
\end{table}
With $B=\|\widehat\beta\|$, the direct teacher answer is reachable for each patient separately in all three families. For two families, hitting all 200 simultaneously would require a larger budget. This is a feasibility calculation using the external target vector. The hypothetical edits are neither selected nor scored as predictors. No clinical outcomes enter it.

\paragraph{Recalibrating the deployed answers.}
We also evaluated a narrower class of rescales. Stack the centered contrasts for all three pairs. Projecting the teacher contrast onto the single vector of fitted contrasts gives an optimal scalar of $0.9431$ and $Q_{\rm swap}=0.07934$, compared with the observed $0.07905$. Allowing a separate arbitrary linear combination of the three fitted scores for each teacher raises the ceiling to $0.09627$. Each centered contrast is projected on the same column space of centered fitted scores. Linearity preserves the pair identities. The corresponding ceiling using only the native Cox axis is $0.08133$. These are descriptive in-sample projections, unlike the source-only shared-axis control.

\section{Implementation and Checks for the Moment Writer}
\label{app:messages}
\paragraph{Geometry and scope.}
Let $K=G^{-1}X^\top$. Completing the square yields
\[
 L(w,\alpha)-L(KQ\alpha,\alpha)=
 \|G^{1/2}(w-KQ\alpha)\|^2.
\]
The squared excess of Eq.~\eqref{eq:install} is $\sum_{j>r}\sigma_j^2 (v_j^\top\alpha)^2$. The bound in Proposition~\ref{prop:messages} uses the unnormalized loss in Eq.~\eqref{eq:full}. A repeated singular value allows different optimal bases. The converse assumes continuity only for the encoder. Encoding digits discontinuously into an infinitely precise real is outside this model. For a source ellipsoid $\alpha=L_0 b,\ \|b\|\leq 1$, apply the argument to $TL_0$. If $L_0$ is nonsingular, encode the top right singular coordinates of $L_0^{-1}\alpha$. For singular $L_0$, one uses minimum-norm coordinates in its identifiable subspace. This permits a declared sampling covariance to change the export. The empirical test used the unweighted support ball.

\begin{figure*}[htbp]
\centering
\includegraphics[width=\textwidth]{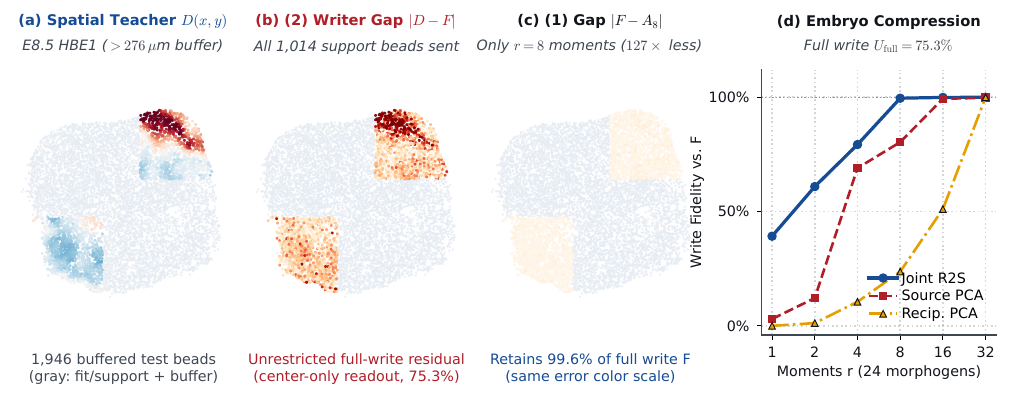}
\caption{\textbf{Two-dimensional spatial-field walkthrough of the writer gap $|D-F|$ versus message compression gap $|F-A_r|$ on a spatially buffered E8.5 mouse-embryo Slide-seqV2 section.} Across $7{,}176$ beads of an E8.5 mouse-embryo Slide-seqV2 section \citep{sampathkumar2023}, we enforce a $\ge 276.3\,\mu\mathrm{m}$ physical exclusion buffer ($3{,}201$ buffer beads omitted; gray silhouette shows training, support and buffer coordinates) separating $1{,}015$ private source-training beads and $n=1{,}014$ shared unlabeled support beads from $1{,}946$ spatially buffered held-out evaluation beads (zero shared dual-ring neighbors). Fitting a $24$-morphogen dual-ring spatial-neighborhood regression directly to measured target counts ($q=48$ ring features) and transferring into a center-bead-only linear readout ($p=32$, $\lambda=0.15$): \textbf{(a)} centered spatial-teacher target field $D(x,y)$ on the $1{,}946$ buffered held-out beads (embryonic hemoglobin \emph{HBE1}); \textbf{(b)} even when all $1{,}014$ support answers are sent, a center-only recipient readout defines the unrestricted full-write ceiling ($U_{\mathrm{full}}=75.3\%$, leaving structured boundary residual $|D-F|$ along the blood-island niche); \textbf{(c)} sending only $r=8$ joint moments ($127\times$ fewer scalars than $1{,}014$ support answers) retains $99.6\%$ of the full write $F$ (versus $80.4\%$ for source PCA and $23.7\%$ for recipient PCA), making $|F-A_8|$ nearly vanish on the identical error scale; \textbf{(d)} multi-morphogen compression fidelity relative to $F$ across $r\in\{1,2,4,8,16,32\}$.}
\label{fig:spatial-walkthrough}
\end{figure*}

For a linear model of the support change with $q$ estimable coordinates, $r\geq\operatorname{rank}(T)$ entirely removes compression error. Suppose the statistical estimator has a limiting Gaussian perturbation in those coordinates. The written change then inherits the limiting covariance of the full ridge response, conditional on the fixed designs. With $r<\operatorname{rank}(T)$ a direction of positive full-write gain is lost by any linear encoder. These observations concern fidelity to a particular receiver. Even the full ridge response generally differs from the teacher. Figure~\ref{fig:spatial-walkthrough} illustrates the distinction between the spatial writer gap $|D-F|$ and the message compression gap $|F-A_r|$ directly on a 2D mouse-embryo spatial transcriptomics tissue slice \citep{sampathkumar2023}.

\paragraph{Fixed design and exact checks.}
We reused the training RNA basis and states from the original Open Problems study. Its seven source donors contribute 66,175 cells. From the 62,079 cells left after excluding 4,096 support inputs, a fixed permutation gives seven nonoverlapping blocks of 8,192. Each pair of multivariate regressions uses ordinary least squares with an intercept on the same row-standardized 300-dimensional truncated SVD basis (spanning $q=299$ centered revision coordinates). That unsupervised basis used the entire training RNA collection, including support cells. Outcomes from support cells enter neither fit. The source family on these profiles is the column space of the centered basis. The 512 context features are standardized once using support means and standard deviations. For each pair the common starting readout is the small teacher's ridge fit with an unpenalized intercept. Slopes are updated in these coordinates. Centering removes offsets from both $U$ and rank.

No external profile or outcome determines either side of Eq.~\eqref{eq:operator}. The fractions $\sum_{j\le r}\sigma_j^2/\sum_j\sigma_j^2$ at $r=8,32,128$ are $0.1992,0.6066,0.9428$. The corresponding worst excesses are $0.9070,0.3862,0.0406$. On the realized changes, excesses divided by panel size and averaged over fits and proteins were $0.00546,0.00265,0.00037$. At 32, source and recipient principal directions gave $0.00306$ and $0.00316$. A separate pivoted QR and Cholesky calculation reproduced the spectral result at 32. Reconstructing the 1,111,040 external Kotliarov increments from the saved messages and operator agreed within $9\times10^{-16}$ in absolute value.

\paragraph{Communication and inference.}
When the source supplies $Z$ at enrollment, the receiver can return the $r$ by 301 linear map for slope and intercept coordinates. For $r=32$ the source and receiver then store 9,632 and 16,384 numbers respectively. The leading linear algebra uses a thin SVD of the $4{,}096$ by 512 and $4{,}096$ by 300 panels and a 512 by 299 cross-map. One CPU run with two threads took 1.45\,s for factorization and numerical checks after input preparation. This excludes the shared RNA basis, frozen features and teacher fits. Forming the actual messages from coefficient differences agrees with the support contrasts within $2.7\times10^{-14}$. Per update the two matrix products use $301r$ and $512r$ multiply-adds per antigen. At inference there is one 512-coordinate readout per antigen and no source evaluation. Sending 128 joint moments achieves a $32\times$ reduction relative to transmitting all 4,096 support predictions and a $2.34\times$ reduction relative to all $q=299$ centered source basis coordinates.

\paragraph{Controls at 32 scalars.}
For source or recipient principal directions, project the change on the leading 32 left singular vectors of the corresponding support design and apply $K$. Random orthonormal contrasts use a fixed rank-32 subspace of the source space. A correspondence control cyclically shifts the 32 messages at decoding. Point controls query individual values at 32 random profiles or 32 rows selected by pivoted QR on the transposed context design and fit ridge with the same average-loss penalty. A stronger design control pivots the orthonormal source basis augmented by the normalized constant and takes the minimum-norm interpolant in those coordinates before applying $K$. It therefore knows the source family. Point queries can save teacher evaluations if the source lacks a coefficient interface. An aggregate of 4,096 responses uses more support information than a single response.

\begin{table}[htbp]
\centering
\caption{Additional 32-scalar point-query and random-subspace controls across the three CITE-seq cohorts (entries report revision fidelity $U$ and measured protein rank gain $\Delta\rho$, comparing global support-panel feature scaling with subset-level local scaling).}
\label{tab:morepoints}
\small
\begin{tabular}{@{}lrrrrrr@{}}
\toprule
 &\multicolumn{2}{c}{Kotliarov}&\multicolumn{2}{c}{Hao}&\multicolumn{2}{c}{Open Problems}\\
\midrule
Random source contrasts & .00257& .00091& .01126& $-.00007$& .01619& .00125\\
Pivoted context, support scale & $-.38485$& $-.04145$& $-.93581$& $-.03065$& $-.73822$& $-.05000$\\
Pivoted context, local scale & $-.38829$& $-.04190$& $-.96908$& $-.03246$& $-.76218$& $-.05117$\\
Random points, local scale & $-.64190$& $-.04549$& $-1.02314$& $-.03310$& $-.97399$& $-.06009$\\
\bottomrule
\end{tabular}
\end{table}

\paragraph{Variation across fits.}
Table~\ref{tab:seven} conditions on a single fitted pair at a time. The primary statistic first pools squared errors within each donor, then averages $U_i$. Its value need not equal the average of the seven ratios. Donor intervals resample donors 4,000 times holding the fits fixed. The three studies use 2,560, 2,048 and 1,000 real cells respectively. At 32 moments the paired differences in $U$ against source principal directions were $0.00457$ $[0.00349,0.00572]$, $0.01610$ $[0.01467,0.01761]$ and $0.00904$ $[0.00586,0.01175]$. Rank gain against that control differed by $0.00052$, $0.00095$ and $0.00133$.
\begin{table}[htbp]
\centering
\caption{Joint 32-moment write across the seven disjoint training blocks. Entries report donor-averaged revision fidelity $U$ and measured protein rank gain $\Delta\rho$.}
\label{tab:seven}
\begin{tabular}{@{}crrrrrr@{}}
\toprule
 &\multicolumn{2}{c}{Kotliarov}&\multicolumn{2}{c}{Hao}&\multicolumn{2}{c}{Open Problems}\\
Block & $U$&$\Delta\rho$&$U$&$\Delta\rho$&$U$&$\Delta\rho$\\
\midrule
1& .0181&.0061& .0732&$-.0019$& .1107& .0143\\
2& .0404&.0018& .0913&.0085& .1166& .0079\\
3& .0315&.0051& .0650&.0024& .1203& .0107\\
4& .0382&.0075& .0816&.0034& .1184& .0115\\
5& .0226&.0009& .0777&.0062& .1120& .0120\\
6& .0352&.0067& .0974&$-.0019$& .1204& .0094\\
7& .0305&.0043& .0700&.0002& .1145& .0068\\
\bottomrule
\end{tabular}
\end{table}

\subsection{Matched Multi-Budget Comparisons Across $r\in\{8,32,128\}$}
\label{app:matched}
Table~\ref{tab:matched} details the matched single-design versus joint SVD moment comparisons across communication budgets $r\in\{8,32,128\}$ corresponding to Table~\ref{tab:moments}, evaluated on identical seven-block source fits, common initial readout, shared 4,096-cell support panel and ridge penalty $\lambda=0.1$.

\begin{table}[htbp]
\centering
\caption{Matched-budget single-design versus joint exports (detailed paired-comparison view corresponding to the $r\in\{8,32,128\}$ rows of Table~\ref{tab:moments}). Each pair reports the fraction $U$ of the teacher revision explained and the gain $\Delta\rho$ in Spearman correlation against measured proteins. Source and recipient rows use the leading left singular vectors of the corresponding support design. The joint directions depend on both. The full write sets the reference for compression.}
\label{tab:matched}
\small
\setlength{\tabcolsep}{7pt}
\begin{tabular}{@{}rlrrrrrr@{}}
\toprule
& & \multicolumn{2}{c}{Kotliarov} & \multicolumn{2}{c}{Hao} & \multicolumn{2}{c}{Open Problems}\\
\cmidrule(lr){3-4}\cmidrule(lr){5-6}\cmidrule(l){7-8}
Size & Directions & $U$ & $\Delta\rho$ & $U$ & $\Delta\rho$ & $U$ & $\Delta\rho$\\
\midrule
8 & Source & .01061 & .00014 & .02765 & $-.00060$ & .03722 & .00286\\
& Recipient & .01136 & .00009 & .02514 & $-.00028$ & .03395 & .00251\\
& Joint & .01157 & .00074 & .02872 & $-.00023$ & .03552 & .00273\\
\midrule
32 & Source & .02634 & .00412 & .06342 & .00146 & .10713 & .00904\\
& Recipient & .02395 & .00528 & .06380 & .00145 & .09528 & .00950\\
& Joint & .03091 & .00463 & .07952 & .00240 & .11617 & .01037\\
\midrule
128 & Source & .03387 & .00925 & .09925 & .00406 & .14280 & .01343\\
& Recipient & .02849 & .01174 & .09933 & .00479 & .14437 & .01492\\
& Joint & .03493 & .01183 & .10965 & .00491 & .15443 & .01519\\
\midrule
Full & Ridge & .03638 & .01222 & .11193 & .00483 & .15727 & .01558\\
\bottomrule
\end{tabular}
\end{table}

\paragraph{Fidelity to the revision.}
At $r=128$, the joint export improves $U$ over recipient-only directions for every single donor across all three cohorts, with paired mean gains of $+0.00644$ $[0.00593,0.00702]$ on Kotliarov, $+0.01031$ $[0.00958,0.01101]$ on Hao and $+0.01007$ $[0.00959,0.01035]$ on Open Problems. Relative to source-only directions, joint moments gain $+0.00107$ $[-0.00012,0.00237]$, $+0.01040$ $[0.00914,0.01160]$ and $+0.01164$ $[0.00928,0.01362]$. At $r=32$, joint moments likewise lead both single-side baselines on $U$ across all three cohorts ($+0.00457$ and $+0.00696$ on Kotliarov).

\paragraph{Measured surface-protein rank gain.}
At $r=128$, joint moments attain the highest measured rank gain $\Delta\rho$ in all three cohorts simultaneously ($0.01183$, $0.00491$ and $0.01519$), recovering $96.8\%$, $101.7\%$ and $97.5\%$ of the full 4,096-answer ridge write ($0.01222$, $0.00483$ and $0.01558$) while beating source-only directions by $+0.00258$, $+0.00085$ and $+0.00176$. Paired 95\% confidence intervals use 4,000 donor resamples conditional on the seven fitted source pairs, confirming that $r=128$ joint moments virtually saturate full-communication readout performance at a $32\times$ reduction in scalar transmission.

\section{Multi-Family Clinical Survival Transfer on External Cohorts}
\label{app:swapdetail}
We detail the three-family survival transfer summarized in Section~\ref{sec:survival} and Table~\ref{tab:regimes}, testing whether a \emph{single} frozen scGPT decoder checkpoint can install distinct statistical survival laws for five-year freedom from distant metastasis from primary breast-tumor expression profiles. On a common scale we export the five-year log cumulative hazard
\begin{equation}
 y(x)=\log[-\log S(60\mid x)] ,
 \label{eq:survival}
\end{equation}
which maps smoothly to survival probability $S(60\mid x)=\exp[-\exp y(x)]$. A ridge Cox model supplies $y(x)=\log\widehat H_0(60)+\widehat\beta^\top x$ \citep{cox,simon}, while Weibull and log-normal accelerated failure time (AFT) models fit the same 200 training patients with distinct parametric event-time distributions and export Eq.~\eqref{eq:survival} on 64 writing and 22 calibration profiles.

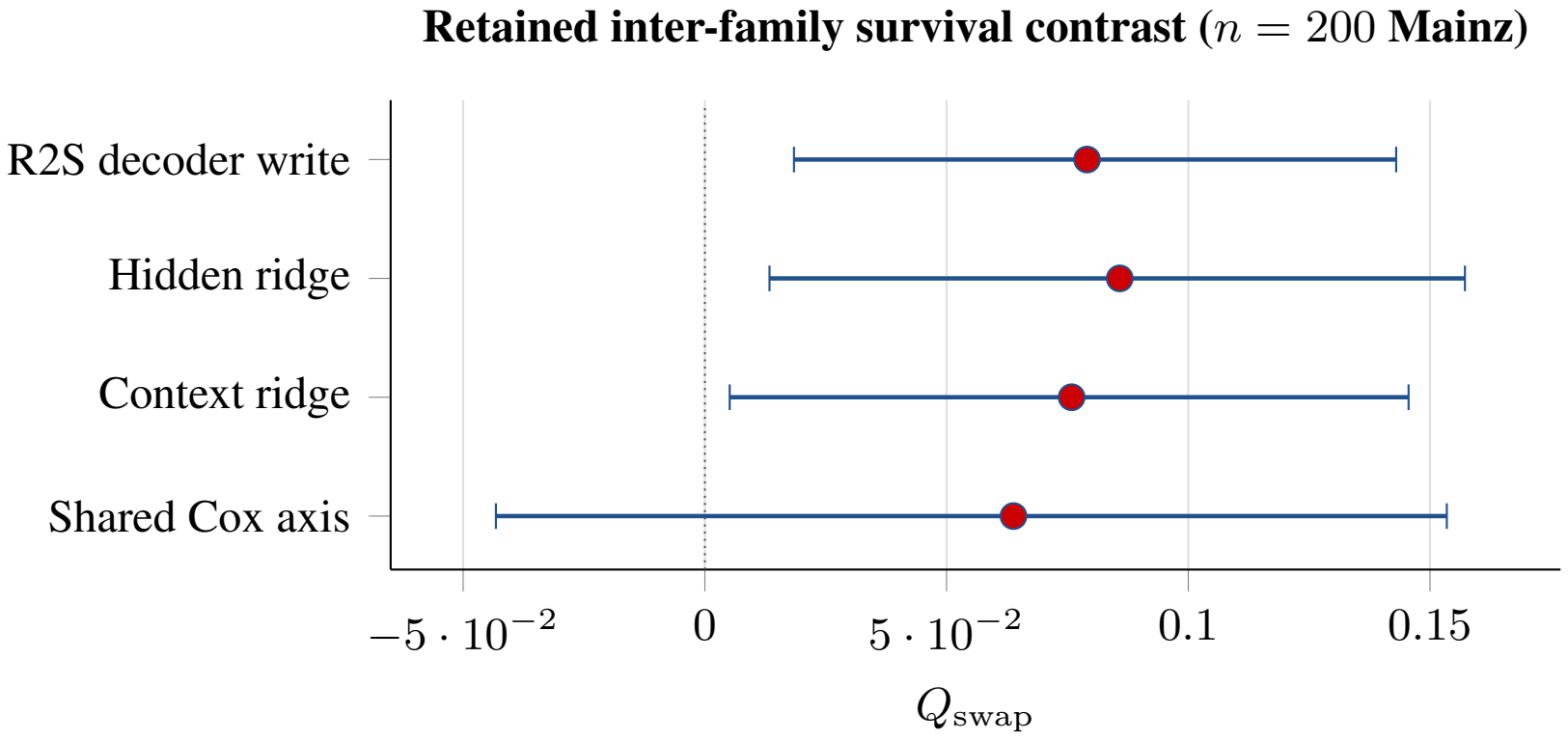
\begin{figure}[htbp]
\centering\begingroup
\centering
\begin{tikzpicture}
\begin{axis}[width=.56\linewidth,height=4.8cm,axis lines*=left,tick align=outside,
 tick label style={font=\footnotesize},label style={font=\small},title style={font=\small\bfseries},
 scaled ticks=false,title={Retained inter-family survival contrast ($n=200$ Mainz)},
 xmin=-.065,xmax=.177,ymin=.55,ymax=4.5,
 ytick={1,2,3,4},yticklabels={Shared Cox axis,Context ridge,Hidden ridge,R2S decoder write},
 xtick={-.05,0,.05,.10,.15},xlabel={$Q_{\rm swap}$},xmajorgrids,grid style={draw=black!12}]
\addplot[axisgrey,densely dotted,no marks] coordinates {(0,.55)(0,4.46)};
\addplot+[only marks,mark=*,mark size=2.5pt,writeblue,error bars/.cd,x dir=both,x explicit,
error bar style={line width=.85pt,draw=writeblue}] table[x=Q,y=k,x error minus=lo,x error plus=hi]{figures/swap.dat};
\end{axis}
\end{tikzpicture}
\endgroup
\caption{Preservation of inter-family statistical disagreement ($Q_{\rm swap}$, with 95\% paired patient-bootstrap intervals) across 200 external Mainz breast-cancer patients after installing Cox, Weibull and log-normal survival teachers into a single frozen scGPT decoder.}
\label{fig:interchange}
\end{figure}

\paragraph{External evaluation and inter-family contrast.}
In the whole-human scGPT checkpoint \citep{scgpt}, Eq.~\eqref{eq:nativewrite} modifies only the rank-one survival channel of the decoder's affine layer while leaving the backbone, first decoder layer and final readout untouched. For any pair of survival families with centered teacher log-cumulative-hazard difference $dT$ and centered installed write difference $dW$ across the 200 external Mainz patients \citep{mainz}, define
\begin{equation}
 Q_{\rm swap}=1-\frac{\sum_{\rm pairs}\|dW-dT\|^2}
                         {\sum_{\rm pairs}\|dT\|^2}.
 \label{eq:swap}
\end{equation}
Reusing a single fixed predictor across families yields $Q_{\rm swap}=0$. Across the 200 external Mainz patients, the closed-form rank-one writes achieve $Q_{\rm swap}=0.079$ ($95\%$ bootstrap interval $[0.018,0.143]$; pairwise scores $0.1024$ for Cox--Weibull, $0.0877$ for Cox--log-normal and $0.0519$ for Weibull--log-normal; Figure~\ref{fig:interchange}) and exceed a shared Cox prognostic axis with per-family affine rescaling ($+0.0152$). All three installed writes deliver strong out-of-cohort patient risk ordering ($C=0.615,0.648,0.665$), with Weibull and log-normal writes also lowering censoring-weighted five-year Brier loss relative to their direct parametric teachers ($0.157\to 0.119$ and $0.160\to 0.115$; Table~\ref{tab:mainz}). Reloading the saved rank-one edit reproduces cached decoder outputs within $7.36\times10^{-6}$, and removing it restores native checkpoint predictions identically.

\begin{table}[htbp]
\caption{External clinical survival transfer across 200 Mainz patients for three statistical survival families installed into one shared scGPT decoder. $C$ denotes Harrell concordance (higher is better); five-year Brier loss is weighted for censoring (lower is better). Each entry shows direct statistical source / installed R2S decoder write.}
\label{tab:mainz}
\centering
\begin{tabular}{@{}lcc@{}}
\toprule
Statistical source & $C$ $\uparrow$ & Brier $\downarrow$\\
\midrule
Cox proportional hazards & .686 / .615 & .137 / .141\\
Weibull AFT & .658 / .648 & .157 / .119\\
Log-normal AFT & .653 / .665 & .160 / .115\\
\bottomrule
\end{tabular}
\end{table}

\paragraph{Separate query-dictionary Cox validation on 198 TRANSBIG patients.}
A separate recipient interface (detailed in Appendix~\ref{app:survival}, Table~\ref{tab:cox}) evaluates the query-dictionary and eight-coefficient decoder-refinement realization of the same ridge Cox source on 198 external node-negative breast-cancer patients from the TRANSBIG consortium \citep{desmedt} (51 distant-metastasis events across follow-up, 35 within five years): the initial dictionary query attains Harrell concordance $C=0.654$ (five-year Brier $0.1632$), and refining eight coefficients through the frozen decoder attains $C=0.660$ ($95\%$ bootstrap interval $[0.575,0.734]$, five-year Brier $0.1678$, versus $C=0.675$ and Brier $0.1964$ for direct ridge Cox).

\section{Second-Order Response Mixture Bound}
\label{app:geometry}
Fix a probe context or a distribution over generic probe contexts, and let $F(e)$ denote a differentiable vector of network responses in common coordinates (for categorical distributions, log-odds relative to a fixed reference class eliminate arbitrary logit offsets). For any affine combination $\bar e=\sum_j c_j e_j$ of reference embeddings with $\sum_j c_j=1$, if the operator norm of the second derivative $D^2 F$ is bounded by $L$ along every segment connecting $\bar e$ to $e_j$, then
\begin{equation}
 \left\|F(\bar e)-\sum_jc_jF(e_j)\right\|
 \leq \frac L2\sum_j|c_j|\,\|e_j-\bar e\|^2 .
 \label{eq:bound}
\end{equation}
Expanding $F(e_j)$ to second order around $\bar e$ yields remainder norm at most $\frac{L}{2}\|e_j-\bar e\|^2$ along each segment; the zeroth-order terms sum to $F(\bar e)$ because $\sum_j c_j=1$, and the first-order derivative terms $DF(\bar e)(e_j-\bar e)$ cancel identically because $\sum_j c_j(e_j-\bar e)=0$. Applying the triangle inequality establishes Eq.~\eqref{eq:bound}, motivating why response-space log-linear mixture weights transfer directly to input embedding rows with second-order local fidelity.

\section{Language Reference-Dictionary Solver and Adaptive Shrinkage}
\label{app:langdesign}
Pythia-160M (step 143,000; 12 layers, hidden width 768) tokenizes WikiText-103 into 119.3 million tokens across 28,472 articles: 27,048 articles supply count statistics, 569 supply held-out token-evaluation articles, and 855 disjoint articles are reserved exclusively for the multi-piece whole-word evaluation (\S\ref{sec:wholewords}, Appendix~\ref{app:frozen-language}). Evaluation windows retain 32--255 preceding context tokens, with nested count samples across $N\in\{2,4,8,32,128\}$.

From 2,126 space-prefixed alphabetic vocabulary tokens with at least 5,000 corpus occurrences, stratified random partitions assign 256 tokens to validation, 768 to three reference subsets of 256 each (subsets A, B and C), and 1,102 to the held-out test set (70,477 evaluation windows). The reference dictionary comprises 11,344 lower-frequency intact tokens (500--4,999 occurrences) together with the 256 tokens of reference subset A ($K=11{,}600$ intact dictionary atoms in total), while subsets B and C serve for hyperparameter and step-rule validation without accessing any test contexts.

\paragraph{Dirichlet--multinomial screening, log-linear matching and leave-one-count-out shrinkage.}
The statistical source exports successor counts over the 1,024 most frequent vocabulary tokens plus one coarse residual bucket ($1{,}025$ buckets total). For each intact reference token $j$, we average its predictive class distribution across 128 generic prefixes (omitting prefixes containing $j$) and apply $2\%$ background smoothing toward corpus marginals to obtain $\widetilde F_j$. The masked placeholder $e_0$ is the mean embedding of the 256 reference-A tokens. Given an observed target count histogram $\{n_b\}$ ($N=\sum_b n_b$), Dirichlet--multinomial likelihood under concentration $\kappa$,
\[
 \omega_j \ \propto\ \prod_{b:n_b>0}
 \frac{\Gamma(\kappa\widetilde F_j(b)+n_b)}{\Gamma(\kappa\widetilde F_j(b))},
\]
screens the top 256 reference atoms and normalizes their posterior weights to $\omega$. Parametrizing signed mixture weights $c=\omega+w-\omega\sum_j w_j$ ($\sum_j c_j=1$), we solve the strictly convex penalized log-linear objective
\begin{align}
 p_c &= \softmax\!\left(\sum_j c_j\log\widetilde F_j\right),\nonumber\\
 \widehat w &= \arg\min_w
       -\sum_b \frac{n_b}{N}\log p_c(b)+\lambda\lVert w\rVert_2^2 ,
 \label{eq:loss}
\end{align}
using Adam initialization followed by L-BFGS to gradient infinity-norm tolerance $10^{-6}$ (with $(\kappa,\lambda)=(1000,3)$ for $N\le 8$, $(100,3)$ for $N=32$, and $(100,0.3)$ for $N=128$). This optimization operates entirely on cached $256\times 1{,}025$ response tables and requires zero gradients through the language model.

To select the shrinkage step $t\in\{0,1/4,1/2,3/4,1\}$ along $e(t)=e_0+t(\sum_j c_j e_j-e_0)$ without evaluation sentences, for each occupied bucket $b$ ($n_b>0$) we delete one count, refit $c^{(-b)}$, and score the held-out bucket's mean predictive probability $\bar F_{e^{(-b)}(t)}(b)$ across generic prefixes:
\begin{equation}
 R_v(t)=-\sum_{b:n_b>0}\frac{n_b}{N}\log\bar F_{e^{(-b)}(t)}(b).
 \label{eq:loo}
\end{equation}
Pooling $R_v(t)$ across tokens written at the same sample size $N$ (requiring at least 16 valid prefixes to vote) selects monotone adaptive steps $t=(0.25,0.25,0.50,0.75,1.00)$ across $N=(2,4,8,32,128)$. At $t=0$, output interpolation and placeholder evaluation agree within $3.6\times10^{-6}$ nats.

\begin{table}[htbp]
\centering
\caption{Summary of held-out evaluation benchmarks on Pythia-160M across $1{,}102$ masked vocabulary tokens ($70{,}477$ windows, $N=32$ coarse successor counts). Standard errors (SE) and 95\% intervals use 2,000 paired token resamples.}
\label{tab:decisions}
\begin{tabular}{@{}p{1.35in}p{2.95in}p{2.12in}@{}}
\toprule
Comparison & Evaluated contrast & Held-out outcome\\
\midrule
Advantage over calibration & Output calibration ($4{,}096$ contexts) minus R2S write ($N=32$) & $+0.4672$ nats (SE $0.0310$; wins $771/1{,}102$ tokens)\\
Parameter--response pairing & Permuted reference dictionary minus R2S write & $+2.3672$ nats (SE $0.0598$)\\
Advantage over kernel ridge & Count-to-row kernel ridge minus R2S write (pooled / full step) & $+0.2220$ and $+0.2405$ nats\\
Single-pass vs.\ output pool & 256-pass dynamic output mixtures vs.\ single-pass R2S write (256-token subset) & Output mixtures lower loss by $0.0232$ and $0.0982$ nats ($256\times$ passes)\\
Adaptive step shrinkage & Monotone steps $(0.25,0.25,0.50,0.75,1.00)$ across $N\in\{2,\dots,128\}$ & Beats unshrunk step by $+1.3367$ nats at $N=2$\\
Fine-grained mechanism & Gain within unseen residual bucket and over static atom table & $+0.5082$ (SE $0.0226$) and $+0.8673$ (SE $0.0277$) nats\\
Downstream context propagation & Loss reduction two to eight positions after the written token & $+0.1100$ nats overall ($+0.1745$ in 8-token window)\\
\bottomrule
\end{tabular}
\end{table}

\section{Matched-Budget Calibration, Full-Article Joint Writes and Scaling}
\label{app:joint}
\begin{figure}[htbp]
\centering
\begingroup
\pgfplotsset{r2slang/.style={width=\linewidth,height=4.8cm,axis lines*=left,tick align=outside,
 tick label style={font=\footnotesize},label style={font=\small},title style={font=\small\bfseries},
 ymajorgrids,grid style={draw=black!12},legend style={font=\footnotesize,draw=none,fill=white,fill opacity=.9,text opacity=1,cells={anchor=west}},
 xlabel={Source occurrences},scaled ticks=false}}
\begin{minipage}{.485\linewidth}
\centering
\begin{tikzpicture}
\begin{axis}[r2slang,title={(a) Adaptive leave-one-out step},ylabel={Next-token loss (nats)},
 xmin=.7,xmax=7.3,ymin=3.8,ymax=7.18,xtick={1,2,3,5,7},xticklabels={2,4,8,32,128},
 ytick={4,5,6,7},legend pos=north east]
\addplot+[writeblue,thick,mark=*,mark size=2pt] table[x=k,y=pooled]{figures/confirmation.dat};
\addlegendentry{Pooled step}
\addplot+[calorange,dashed,thick,mark=square*,mark size=1.8pt] table[x=k,y=full]{figures/confirmation.dat};
\addlegendentry{Full step}
\addplot+[axisgrey,densely dotted,thick,no marks] table[x=k,y=blank]{figures/confirmation.dat};
\addlegendentry{Placeholder}
\end{axis}
\end{tikzpicture}
\end{minipage}\hfill
\begin{minipage}{.485\linewidth}
\centering
\begin{tikzpicture}
\begin{axis}[r2slang,title={(b) Matched-budget dictionary write},ylabel={Next-token loss (nats)},
 xmin=2.6,xmax=12.4,ymin=3.78,ymax=6.12,xtick={3,5,7,9,12},xticklabels={8,32,128,512,4096},
 ytick={4,4.5,5,5.5,6},legend pos=north east]
\addplot+[writeblue,thick,mark=*,mark size=2pt] table[x=k,y=write]{figures/matched.dat};
\addlegendentry{Dictionary write}
\addplot+[calorange,thick,mark=square*,mark size=1.8pt] table[x=k,y=cal]{figures/calibration.dat};
\addlegendentry{Fixed calibration}
\addplot+[axisgrey,dashed,thick,mark=triangle*,mark size=2pt] table[x=k,y=best]{figures/hindsight.dat};
\addlegendentry{Oracle calibration}
\end{axis}
\end{tikzpicture}
\end{minipage}
\endgroup
\caption{Adaptive sample-size shrinkage across $N\in\{2,4,8,32,128\}$ on 1,102 held-out tokens (left), and matched-observation comparison against fixed and oracle-smoothed output calibration on 256 validation tokens (right).}
\label{fig:curves}
\end{figure}
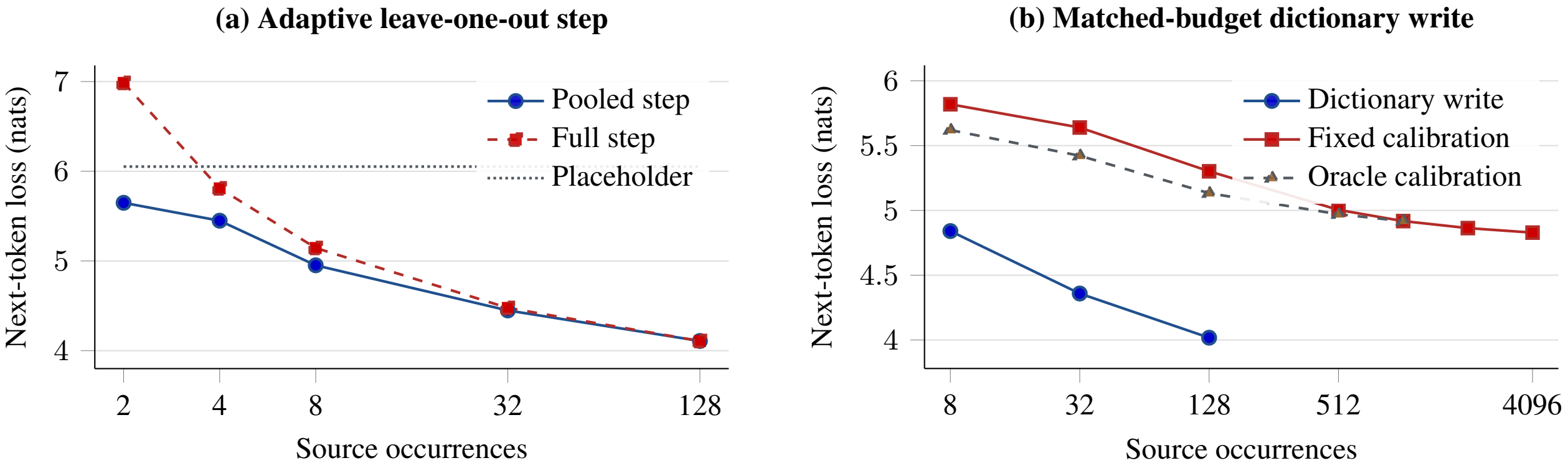
\begin{table}[htbp]
\centering
\caption{Matched-observation comparison on 256 tokens (full-vocabulary nats per target; lower is better). At $N\in\{8,32,128\}$, coarse counts are tallied from the exact same occurrences provided to output calibration, including oracle smoothing selected in hindsight on evaluation loss.}
\label{tab:curve}
\begin{tabular}{rrrrr}
\toprule
Occurrences $N$ & Fixed calibration & Oracle-smoothed calibration & Oracle smoothing & R2S dictionary write\\
\midrule
8 & 5.8191 & 5.6199 & 16 & \textbf{4.8405}\\
32 & 5.6396 & 5.4218 & 64 & \textbf{4.3585}\\
128 & 5.3018 & 5.1328 & 64 & \textbf{4.0175}\\
512 & 5.0041 & 4.9705 & 64 & ---\\
1,024 & 4.9176 & 4.9176 & 256 & ---\\
2,048 & 4.8634 & --- & --- & ---\\
4,096 & 4.8286 & --- & --- & ---\\
\bottomrule
\end{tabular}
\end{table}
Table~\ref{tab:curve} and Figure~\ref{fig:curves} show that R2S with just $N=32$ coarse counts ($4.3585$ nats) substantially outperforms output calibration given $128\times$ more raw occurrences ($4.8286$ nats at $4{,}096$ contexts, and $4.9156$ nats on the 1,102 held-out tokens).

\begin{table}[htbp]
\centering
\caption{Simultaneous installation of 256 masked vocabulary tokens across 569 held-out WikiText-103 articles ($2{,}182{,}770$ scored token positions; per-position NLL in nats). Intervals resample articles.}
\label{tab:joint}
\small
\setlength{\tabcolsep}{5pt}
\begin{tabular}{@{}lrrrrl@{}}
\toprule
Context location & Positions & Intact & Placeholder & R2S ($N=32$) & Gap recovered [95\% CI]\\
\midrule
All scored positions & 2,182,770 & 3.6865 & 3.9954 & 3.8485 & 0.476 [0.469, 0.481]\\
Current token written & 104,793 & 3.7054 & 6.7703 & 4.9895 & 0.581 [0.575, 0.587]\\
Written token in preceding eight & 655,998 & 3.6454 & 4.0621 & 3.8876 & 0.419 [0.411, 0.426]\\
Written token earlier in context & 1,358,221 & 3.6942 & 3.7530 & 3.7386 & 0.245 [0.226, 0.262]\\
Unmasked context and target & 63,758 & 3.9121 & 3.9121 & 3.9121 & Exact preservation\\
\bottomrule
\end{tabular}
\end{table}

\paragraph{Scaling across Pythia 70M--2.8B and morphological robustness.}
Applying the identical $N=32$ reference-dictionary prescription without hyperparameter retuning across five frozen Pythia model scales recovers $63.8\%$ (70M), $54.7\%$ (160M), $56.4\%$ (410M), $43.5\%$ ($[38.3,48.4]$, 1B) and $41.4\%$ ($[36.1,46.4]$, 2.8B) of the intact embedding gap on the 256-token benchmark. Excluding morphological surface-form variants of the target word from the reference dictionary changes gap recovery by only $2.4\%$, confirming that gains reflect distributional alignment rather than string overlap.

\section{Biomedical Cohorts, Decoder Refinement and 20-Donor Ordering Reversal}
\label{app:bio}
For the paired CITE-seq studies, the statistical source computes a 300-component truncated SVD of training RNA, standardizes per-cell coordinates and fits multi-output linear regression (fold-specific teachers exclude support cells' labels). For external CITE-seq cohorts (Hao GSE164378 and Kotliarov Bioconductor release \texttt{kotliarov-pbmc-2020}), library-size normalization and $\log(1+x)$ transformation align 505 of 512 recipient genes in Hao and 485 of 512 in Kotliarov, matching surface antigens uniquely by standardized antibody name.

\begin{table}[htbp]
\centering
\caption{Summary of public biomedical cohorts, sample sizes and evaluation units across the multi-omics, clinical survival and spatial transcriptomics experiments.}
\begin{tabular}{@{}p{1.52in}p{1.98in}p{2.86in}@{}}
\toprule
Dataset & Observations & Role and evaluation unit\\
\midrule
Open Problems CITE-seq & 66,175 training; 1,000 test cells, 134 proteins & Seven-block source refits ($1{,}024\to 8{,}192$), 4,096-cell support panel and held-out evaluation.\\
Kotliarov PBMC & 20 donors, 2,560 cells, 62 antigens & Primary external multi-donor CITE-seq evaluation and 20-donor nonlinear decoder studies.\\
Hao PBMC, GSE164378 & 8 donors, 2,048 cells, 99 antigens & External multi-donor CITE-seq moment-transfer cohort (equal donor weights).\\
Wang breast cancer, GSE2034 & 286 primary tumors & Survival source split: 200 fit teachers, 64 write rank-one decoder, 22 select regularization.\\
Mainz breast cancer, GSE11121 & 200 primary tumors & External three-family survival transfer and null-space continuation audit.\\
TRANSBIG, GSE7390 & 198 primary tumors & Independent multicenter five-year distant-metastasis validation ($C=0.660$).\\
Mouse embryo Slide-seqV2 & 7,176 E8.5 spatial beads, 24 morphogens & Spatially buffered ($\ge 276.3\,\mu\mathrm{m}$) 2D field decomposition of $|D-F|$ vs.\ $|F-A_8|$.\\
Human DLPFC Visium, GSE307403 & 63 donors, 16,128 cortical spots & Independent cross-donor spatial molecular transfer (myelin and synaptic modules; SpatialLIBD source).\\
\bottomrule
\end{tabular}
\end{table}

\begin{figure}[htbp]
\centering\begingroup
\centering
\begin{tikzpicture}
\begin{axis}[width=.52\linewidth,height=4.7cm,axis lines*=left,tick align=outside,
 tick label style={font=\footnotesize},label style={font=\small},title style={font=\small\bfseries},
 ymajorgrids,grid style={draw=black!12},scaled ticks=false,
 title={Surface-protein ranking across 20 external donors},
 ylabel={Spearman correlation},xmin=-.25,xmax=1.25,xtick={0,1},
 xticklabels={Initial dictionary,Decoder-refined (8 coeffs)},ytick distance=.05,grid=major,xmajorgrids=false]
\input{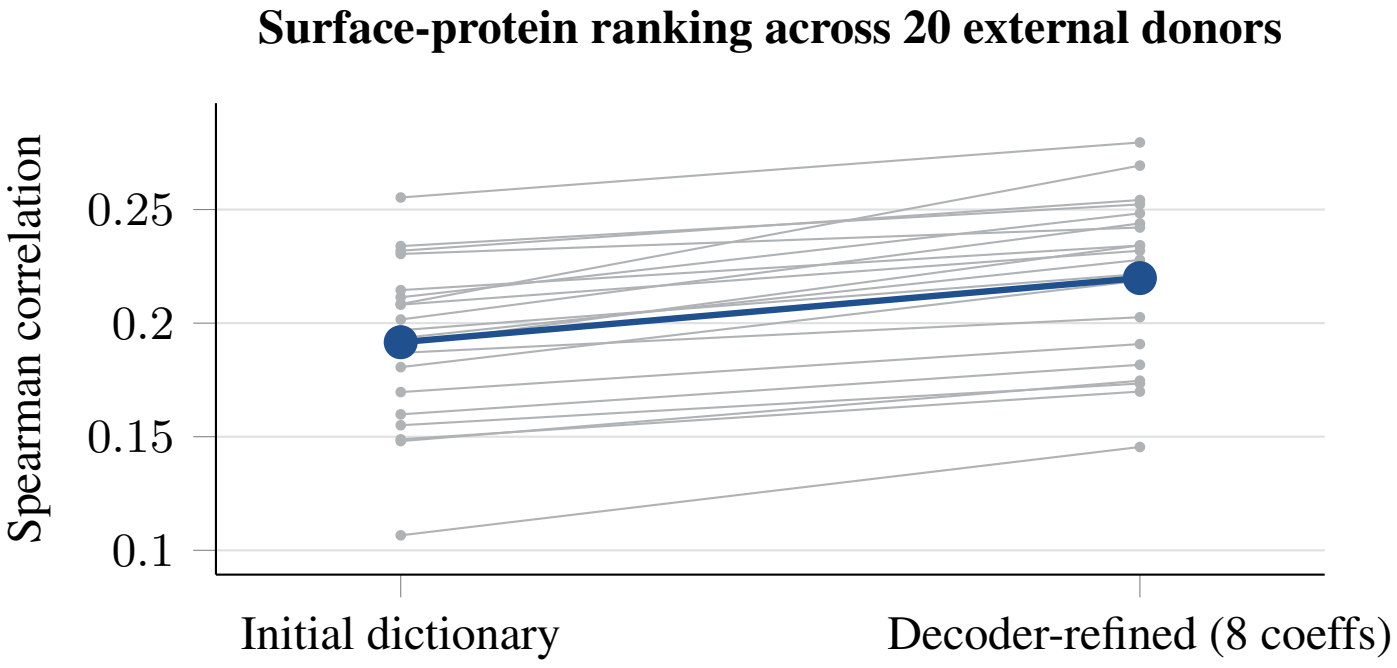}
\addplot[writeblue,very thick,mark=*,mark size=2.6pt] table[x=x,y=mean]{figures/donor-mean.dat};
\end{axis}
\end{tikzpicture}
\endgroup
\caption{Within-donor surface-protein Spearman rank correlation across all 20 external Kotliarov donors before and after refining eight dictionary coefficients through the frozen scGPT decoder ($+0.0282$, $95\%$ interval $[0.0236,0.0337]$; every individual donor improves).}
\label{fig:biology}
\end{figure}

\paragraph{Decoder coefficient refinement across 20 external donors.}
When eight reference-dictionary query coefficients per protein are refined through the frozen scGPT decoder on source cells alone (two epochs of Adam on minibatches of 16 source cells with $\ell_2$ anchor weight $0.05$ toward uniform weights and unit-sum constraint, followed by an affine response-unit calibration; compact storage $259{,}940$ bytes, cold-reload agreement within $3.91\times10^{-6}$), within-donor Spearman correlation against measured surface proteins on the 20 external Kotliarov donors rises from $0.1916$ to $0.2198$, achieving a paired gain of $+0.0282$ ($95\%$ donor-bootstrap interval $[0.0236,0.0337]$) with \emph{all 20 out of 20 external donors improving} (Figure~\ref{fig:biology}).

\subsection{Exact Piecewise-Linear Inversion and 20-Donor Level-versus-Increment Ordering Reversal}
\label{app:revision}
Section~\ref{sec:biology} evaluates exact rank-one monotone decoder inversion across eight source regression expansions ($1{,}024\to 8{,}192$ cells) and 50 shared antigens on the 20 external Kotliarov donors. Each antigen uses a dedicated rank-one channel of the scalar leaky-rectifier decoder (hidden width 512). Starting from a common baseline affine shift predictor fitted to the 1,024-cell teacher, the \emph{level-refitting} rule fits exact inverted shifts $q_i^{-1}(y'_i)$ for the 8,192-cell teacher, whereas the \emph{increment-fitting} rule computes the exact required shift increment $r_i$ in Eq.~\eqref{eq:increment} around the currently installed shift and fits $r_i$ directly. Both rules use 3,072 unlabeled source cells from five training donors for writing and 1,024 cells from two separate source donors to select the ridge penalty from $\{10^{-3},10^{-2},10^{-1},1,10,100\}$, with zero access to external donor measurements.

To invert Eq.~\eqref{eq:inverse} to machine precision, we sort the rectifier breakpoints $-z_j/v_j$ ($v_j\ne 0$), accumulate exact piecewise-linear slopes (jump $(1-\epsilon)|v_j|w_j$ at each kink) and intercepts, and locate each target response by binary search. Reapplying the installed rank-one parameter patches $(W',d')$ in forward passes across external cell states matches the analytical piecewise inverse within $5.4\times10^{-14}$ in double precision.

\begin{table}[htbp]
\centering
\caption{Exact rank-one nonlinear decoder updates across 20 external Kotliarov donors (eight source revisions, 50 antigens; 95\% paired intervals from 4,000 donor resamples). Level refitting yields higher measured protein correlation gain $\Delta\rho$ in 20/20 donors, whereas increment fitting beats level refitting ($\Delta U=+1.624$) and matched hidden-state ridge ($\Delta U=+0.00150$) on revision fidelity $U$ in 20/20 donors (with absolute $U=+0.00358$ $[-0.00171,0.00820]$ spanning zero).}
\label{tab:four}
\small
\setlength{\tabcolsep}{4pt}
\begin{tabular}{@{}lrrll@{}}
\toprule
Procedure & Baseline $\rho$ & Updated $\rho$ & Measured rank gain $\Delta\rho$ [95\% CI] & Revision fidelity $U$ [95\% CI]\\
\midrule
Direct statistical source & .3061 & .3678 & $+.06169\ [ .05964,.06383]$ & $1$\\
R2S level refitting (decoder) & .3069 & .3277 & $+.02074\ [ .01820,.02317]$ & $-1.6201\ [-1.9462,-1.3048]$\\
R2S increment fitting (decoder) & .3069 & .3116 & $+.00465\ [ .00408,.00527]$ & $+.00358\ [-.00171,.00820]$\\
Matched hidden-state ridge ($h$) & .3130 & .3182 & $+.00522\ [ .00466,.00579]$ & $+.00209\ [-.00355,.00710]$\\
Earlier context-layer ridge & .3445 & .3586 & $+.01410\ [ .01298,.01510]$ & $+.02552\ [ .02250,.02878]$\\
\bottomrule
\end{tabular}
\end{table}

\section{External TRANSBIG Survival Validation Details}
\label{app:survival}
Both GSE2034 and TRANSBIG (GSE7390) profiled node-negative primary breast tumors on Affymetrix GPL96 arrays. A 512-gene panel selected by within-patient probe rank variability on the 200 GSE2034 training patients supplies both the ridge Cox source (fourfold partial-likelihood penalty $3$, 77 events, $\widehat H_0(60\text{ months})=0.4294$) and the frozen scGPT recipient. On the 198 external TRANSBIG patients (time-to-distant-metastasis fields \texttt{t.tdm} and \texttt{e.tdm} converted via $365.25/12$ days per month; 51 total events, 35 within five years), censoring-weighted five-year Brier loss and Harrell concordance $C$ are evaluated with 500 paired patient bootstrap resamples (Table~\ref{tab:cox}). Reloading the saved edit, affine calibration and baseline hazard reproduces five-year survival predictions within $7.92\times10^{-7}$.

\begin{table}[htbp]
\centering
\caption{Independent external survival transfer across 198 TRANSBIG breast-cancer patients. $C$ denotes Harrell concordance (higher is better); five-year Brier score is censoring-weighted (lower is better).}
\label{tab:cox}
\begin{tabular}{@{}lrrl@{}}
\toprule
Method & $C$ $\uparrow$ & Five-year Brier $\downarrow$ & Risk correlation with Cox teacher\\
\midrule
R2S dictionary risk write & 0.6538 & \textbf{0.1632} & 0.660\\
R2S decoder-refined eight coefficients & \textbf{0.6599} & 0.1678 & 0.674\\
Conventional cell-state distillation & 0.6574 & 0.1738 & 0.692\\
Direct ridge Cox teacher & 0.6752 & 0.1964 & 1.000\\
Source baseline hazard only & 0.5000 & 0.1758 & ---\\
\bottomrule
\end{tabular}
\end{table}

\section{Cross-Donor Cortical Spatial Transcriptomics Transfer}
\label{app:spatial}
To test whether closed-form rank-one decoder writes generalize across independent human brain donors in spatial transcriptomics, we train ridge-regularized statistical teachers on Visium dorsolateral prefrontal cortex (DLPFC) sections from SpatialLIBD \citep{maynardVisium} (47,681 spots across 12 sections; two sections per fold fit the statistical teacher, a third supplies 256 unlabeled spots for rank-one decoder writing, and a fourth supplies 256 spots for regularization selection from $\{0.01,0.1,1,10\}$). We predict two held-out neurobiological RNA modules whose constituent genes are strictly removed from the receiver's visible count library prior to normalization and binning: a \emph{myelin} module (mean log-normalized expression of \emph{MBP}, \emph{PLP1} and \emph{MOG}) and a \emph{synaptic} module (\emph{SNAP25}, \emph{SYP} and \emph{SYT1}), using a fixed 155-gene center-spot input panel read once by the frozen scGPT encoder. Reloading the saved rank-one decoder matrices and biases reproduces held-out predictions within $4.1\times10^{-5}$.

\begin{figure}[htbp]
\centering
\begin{tikzpicture}
\begin{axis}[width=0.72\linewidth,height=1.82in,xlabel={Donor-level $\Delta R^2$ (R2S inverse write minus hidden-feature ridge)},ylabel={Cumulative fraction of donors},
xtick={-0.08,-0.04,0,0.04,0.08,0.12},xticklabels={$-0.08$,$-0.04$,0,0.04,0.08,0.12},
ymin=0,ymax=1.03,ytick={0,0.25,0.5,0.75,1},legend style={at={(0.025,0.975)},anchor=north west,draw=none,font=\small},
axis line style={axisgrey},tick label style={font=\small},grid=major,grid style={black!10}]
\addplot[const plot,thick,writeblue] table[x=myelin,y=fraction]{figures/spatial-donor-gains.dat};
\addlegendentry{Myelin ($+\Delta R^2 = +0.011$)}
\addplot[const plot,thick,dashed,calorange] table[x=synaptic,y=fraction]{figures/spatial-donor-gains.dat};
\addlegendentry{Synaptic ($+\Delta R^2 = +0.004$)}
\addplot[black!55,densely dotted,forget plot] coordinates {(0,0) (0,1)};
\end{axis}
\end{tikzpicture}
\caption{Empirical cumulative distribution of paired per-donor $R^2$ improvements across 63 independent human DLPFC donors (R2S rank-one decoder write minus hidden-feature ridge). Positive values favor R2S.}
\label{fig:cortex-gains}
\end{figure}
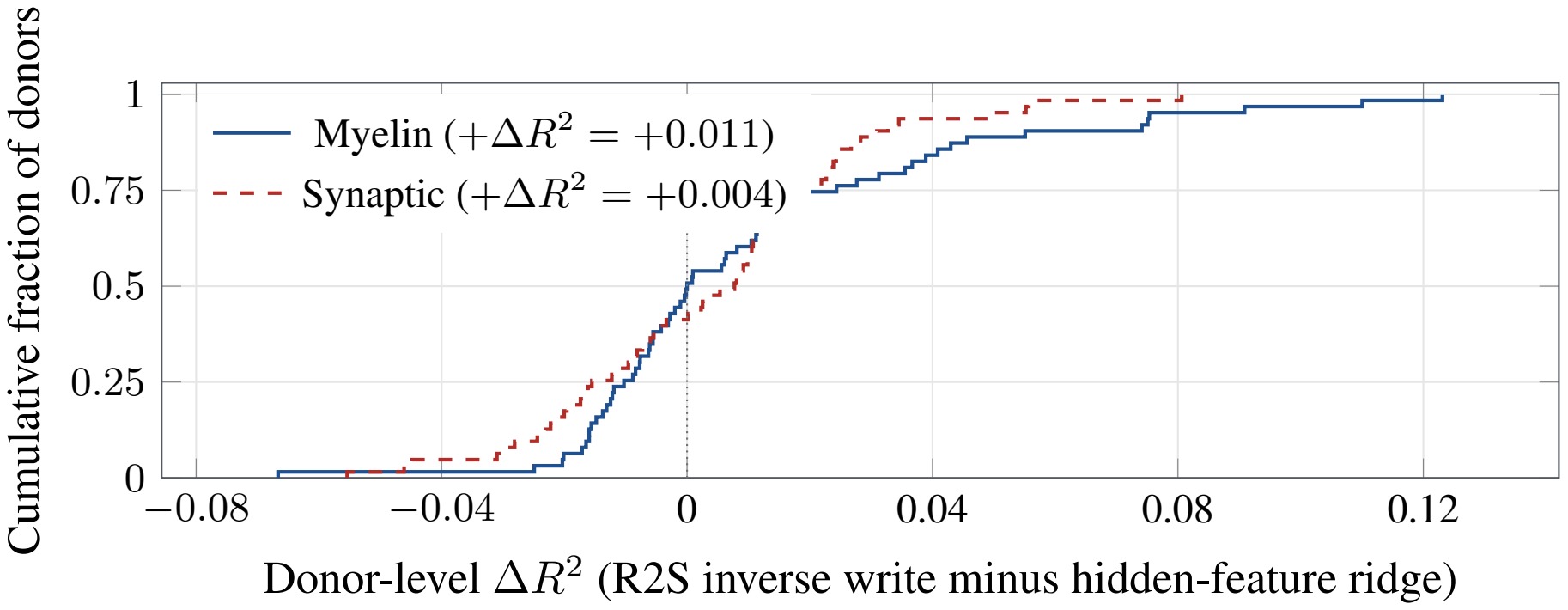

\paragraph{Independent 63-donor evaluation (16,128 cortical tissue spots).}
We lock the three SpatialLIBD source-fold writes without any target-cohort recalibration and evaluate equal-weighted ensemble predictions on an independent human Visium prefrontal cortex study comprising 63 unseen donors (one cortical section and 256 sampled in-tissue spots per donor; 16,128 tissue locations in total; GEO accession GSE307403 \citep{geoSpatialCortex}). Paired 95\% confidence intervals use 5,000 donor resamples. Across all 63 independent donors, R2S closed-form rank-one decoder inversion outperforms matched hidden-feature ridge on both molecular modules (Table~\ref{tab:cortex-external} and Figure~\ref{fig:cortex-gains}), raising mean within-donor $R^2$ to $0.446$ on myelin (paired gain $+0.011$, $95\%$ interval $[+0.003,+0.020]$) and $0.499$ on synaptic expression ($+0.004$) when transferring the spatial-neighborhood teacher, and reaching $R^2=0.460$ and $0.519$ (Spearman $0.633$ and $0.735$) when transferring the center-spot statistical teacher.

\begin{table}[htbp]
\centering
\caption{Independent cross-donor molecular prediction across 63 unseen human DLPFC donors ($16{,}128$ Visium tissue spots, GSE307403). Each target averages three held-out marker genes removed from receiver inputs; columns report equal-donor means of within-donor $R^2$ and Spearman rank correlation.}
\label{tab:cortex-external}
\begin{tabular}{@{}lrrrr@{}}
\toprule
& \multicolumn{2}{c}{Within-donor $R^2$ $\uparrow$} & \multicolumn{2}{c}{Spearman correlation $\uparrow$}\\
\cmidrule(lr){2-3}\cmidrule(lr){4-5}
Method & Myelin & Synaptic & Myelin & Synaptic\\
\midrule
Direct spatial teacher (upper reference) & $0.426$ & $0.580$ & $0.755$ & $0.762$\\
Direct center-spot teacher (upper reference) & $0.569$ & $0.578$ & $0.724$ & $0.759$\\
\midrule
Teacher-answer mean baseline & $-0.193$ & $-0.121$ & --- & ---\\
Hidden-feature ridge & $0.435$ & $0.495$ & $0.630$ & $0.743$\\
Direct squared-loss decoder fit & $0.444$ & $0.500$ & $0.620$ & $0.728$\\
R2S rank-one inverse write (spatial teacher) & $0.446$ & $0.499$ & $0.622$ & $0.727$\\
\textbf{R2S rank-one inverse write (center teacher)} & \textbf{0.460} & \textbf{0.519} & \textbf{0.633} & $0.735$\\
\bottomrule
\end{tabular}
\end{table}

\section{Multi-Piece Whole-Word Slot Installation Across Six Pythia Scales}
\label{app:frozen-language}
We detail the multi-piece whole-word slot installation study of Section~\ref{sec:wholewords}. From WikiText-103 space-prefixed alphabetic words that Pythia's native tokenizer splits into two to four subword pieces (at least 300 support-corpus occurrences and at least eight evaluation windows per split, with 32 preceding context tokens), we randomly partition eligible words into a 128-word validation set (2,453 windows) and two disjoint 512-word held-out test splits (Split A: 11,216 windows; Split B: 11,786 windows) drawn from 855 unseen articles excluded from all earlier experiments. In the single-slot condition, every complete occurrence of the target word is replaced by a single token position initialized to the reference-A mean placeholder $e_0$, and the exact Section~\ref{sec:language} dictionary writer and pooled leave-one-out step rule are applied without hyperparameter retuning across $N\in\{2,8,32,128\}$ coarse 1,025-bucket successor counts.

\paragraph{Cross-scale whole-word recovery and sample-size precision protection.}
On the 128-word validation split at $N\in\{2,8,32,128\}$, single-slot R2S writing recovers $20.7\%$, $47.4\%$, $66.1\%$ ($[59.6,72.2]$) and $75.2\%$ of the next-token NLL gap between an empty slot and native multi-piece tokenization. Across the two 512-word held-out splits on Pythia-160M at $N=32$ (Table~\ref{tab:word-confirmation}), R2S lowers NLL from $5.5772$ to $4.1634$ nats (native multi-piece ceiling $3.2602$ nats, recovering $61.0\%$ $[56.3,65.7]$) on Split A and from $5.4858$ to $4.1555$ nats (ceiling $3.2147$ nats, recovering $58.6\%$ $[52.7,64.5]$) on Split B. Permuting reference-dictionary pairings or substituting another word's counts destroys performance ($+1.934$ [SE $0.097$] and $+1.918$ [SE $0.088$] nats on Split A; $+2.020$ and $+1.885$ nats on Split B). Replicating the exact protocol across five additional frozen Pythia checkpoints from 70M to 2.8B recovers $48.1\%$--$69.8\%$ of native multi-piece reading from $N=32$ coarse counts alone.

To test sensitivity to sample-size uncertainty metadata, we fix the empirical frequency vector $n/N$ and supply scaled pseudo-counts $n'=N'n/N$ across reported sample sizes $N'\in\{N/16,N/4,N,4N,16N\}$ (removing $\min(1,n'_b)$ in leave-one-out scoring Eq.~\eqref{eq:loo}). Under truthful reporting ($N'=N$), R2S strictly improves over the placeholder at every budget ($95\%$ upper excess-loss bounds $-0.2065,-0.7981,-1.2940,-1.5290$ nats across $N\in\{2,8,32,128\}$), whereas overstating sample size by $16\times$ at small budgets ($N=2,8$) incurs $+1.430$ (SE $0.138$) and $+0.328$ (SE $0.042$) nats of excess loss ($0.879$ nats pooled; $0.502$--$1.709$ nats across all tested Pythia scales in Table~\ref{tab:word-confirmation}).

\begin{table}[htbp]
\centering
\caption{Multi-piece whole-word single-slot installation across six frozen Pythia checkpoints ($512$-word held-out Split A and $512$-word held-out Split B across $855$ unseen articles). \emph{NLL gain} is empty-slot minus R2S write loss at $N=32$ coarse counts (nats; SE in parentheses). \emph{Gap recovery} is the percentage of the empty-to-native multi-piece NLL gap closed ($95\%$ bootstrap intervals in brackets). \emph{$16\times$ overstatement penalty} is the excess loss (nats) caused by misreporting $N\in\{2,8\}$ as $16N$ at fixed empirical frequencies, and \emph{Step rises} counts strict increases of the adaptive pooled step across 15 adjacent reported sample sizes.}
\label{tab:word-confirmation}
\small
\setlength{\tabcolsep}{5pt}
\begin{tabular}{@{}lrrrr@{}}
\toprule
Frozen recipient & NLL gain ($N=32$) $\uparrow$ & Gap recovery (\%) $\uparrow$ & $16\times$ overstatement penalty & Step rises\\
\midrule
Pythia-70M (Split A) & 1.551 (0.068) & 69.8 [63.3, 75.7] & +1.709 (0.175) & 7\\
Pythia-160M (Split A) & 1.414 (0.060) & 61.0 [56.3, 65.7] & +0.879 (0.076) & 8\\
Pythia-160M deduped (Split A) & 1.578 (0.058) & 64.4 [60.4, 68.3] & +0.544 (0.055) & 6\\
Pythia-410M (Split A) & 1.992 (0.073) & 62.9 [58.8, 66.8] & +0.502 (0.066) & 4\\
Pythia-1B (Split A) & 1.419 (0.065) & 53.0 [48.8, 57.3] & +0.505 (0.046) & 5\\
Pythia-2.8B (Split A) & 1.321 (0.059) & 48.1 [44.2, 52.1] & --- & ---\\
\midrule
Pythia-160M (Split B) & 1.330 (0.068) & 58.6 [52.7, 64.5] & +0.871 (0.083) & 7\\
\bottomrule
\end{tabular}
\end{table}

\paragraph{Residual-stream transfer and superiority over matched count distillation and output calibration.}
Installing the exact same $N=32$ mixture coefficients directly as an additive patch inside frozen residual-stream layers 1 and 2 (with per-layer pooled LOO step selection) retains $106.8\%$ and $108.4\%$ ($[105.4,112.0]$) of the input-row NLL gain on Split A ($108.2\%$ and $109.8\%$ $[105.1,115.8]$ on Split B; $99.8\%$ and $100.3\%$ on 256 validation vocabulary words), confirming that R2S response-space coefficients transfer across internal transformer interfaces.

Furthermore, across matched sample budgets $N\in\{8,32,128\}$ on Pythia-160M, the gradient-free R2S write consistently outperforms early-stopped L-BFGS gradient count distillation (both $N$-weighted and fixed-weight KL objectives on generic prefixes), subword-mean initialization and direct count prediction (Table~\ref{tab:word-comparators}); relative to additive output calibration fitted directly on $32$, $128$ and $256$ raw target sentences, the $N=32$ count write lowers NLL by $1.019$, $0.658$ and $0.485$ nats on Split A ($0.957$, $0.595$ and $0.419$ nats on Split B).

\begin{table}[htbp]
\centering
\caption{Advantage of single-pass R2S whole-word slot writing over matched-count and output-calibration baselines on Pythia-160M (paired comparator loss minus R2S loss in nats; positive values indicate R2S achieves lower NLL, with SE in parentheses).}
\label{tab:word-comparators}
\small
\setlength{\tabcolsep}{3.4pt}
\begin{tabular}{@{}lrrrrrr@{}}
\toprule
& \multicolumn{3}{c}{Split A (512 held-out words)} & \multicolumn{3}{c}{Split B (512 held-out words)}\\
\cmidrule(lr){2-4}\cmidrule(l){5-7}
Comparator minus R2S (nats $\uparrow$) & $N=8$ & $N=32$ & $N=128$ & $N=8$ & $N=32$ & $N=128$\\
\midrule
Empty placeholder ($e_0$) & $+0.937$ (.069) & $+1.414$ (.060) & $+1.632$ (.051) & $+0.937$ (.063) & $+1.330$ (.068) & $+1.540$ (.065)\\
Direct count source & $+1.316$ & $+1.494$ & $+1.458$ & $+1.348$ & $+1.438$ & $+1.385$\\
Subword-row mean & --- & $+1.235$ & --- & --- & $+1.133$ & ---\\
Count distillation ($N$-KL) & $+0.049$ (.058) & $+0.416$ (.047) & $+0.455$ (.041) & $+0.107$ (.053) & $+0.374$ (.053) & $+0.419$ (.051)\\
Count distillation (fixed KL) & $+0.084$ (.061) & $+0.279$ (.049) & $+0.440$ (.045) & $+0.113$ (.053) & $+0.224$ (.056) & $+0.374$ (.046)\\
Raw-context calibration ($32$ ctx) & --- & $+1.019$ & --- & --- & $+0.957$ & ---\\
\bottomrule
\end{tabular}
\end{table}

\subsection{Path Decomposition of Sample-Size Metadata Protection and Computational Profile}
\label{app:report-path}
To separate how truthful sample-size metadata protects small-sample writes ($N\in\{2,8\}$), let $L(r,t)$ denote test NLL when mixture weights are fitted at reported count $r$ and installed with shrinkage step $t$ at fixed empirical frequencies $n/N$. Because overstating $r=16N$ induces full step $t=1$, inserting the intermediate unshrunk truthful fit $L(N,1)$ yields the exact per-word decomposition
\[
 L(16N,1)-L(N,t_N)
 =\underbrace{L(N,1)-L(N,t_N)}_{\text{step inflation at fixed fit}}
 +\underbrace{L(16N,1)-L(N,1)}_{\text{concentration shift at fixed step}}.
\]
Table~\ref{tab:report-path} shows that adaptive leave-one-count-out step shrinkage and sample-size-aware Dirichlet--multinomial concentration both contribute positively across model scales ($0.535+0.344=0.879$ nats on Pythia-160M Split A; $0.586+0.285=0.871$ nats on Split B; even at $N=2$ where both reports share ridge penalty $\lambda=3$, concentration-aware reference weighting alone accounts for $+0.435$ nats [SE $0.050$] on Split A and $+0.351$ nats [SE $0.048$] on Split B).

\begin{table}[htbp]
\centering
\caption{Decomposition of the $16\times$ sample-size overstatement penalty across frozen Pythia scales (paired means and SE in nats, pooled across $N\in\{2,8\}$). Both adaptive step shrinkage and sample-size-aware reference concentration protect small-sample installations.}
\label{tab:report-path}
\small
\setlength{\tabcolsep}{6pt}
\begin{tabular}{@{}lrrr@{}}
\toprule
Frozen recipient & Step-shrinkage protection & Concentration protection & Total protection gain\\
\midrule
Pythia-160M (Split A) & 0.535 (0.060) & 0.344 (0.034) & 0.879 (0.076)\\
Pythia-160M (Split B) & 0.586 (0.069) & 0.285 (0.032) & 0.871 (0.083)\\
Pythia-70M (Split A) & 1.882 (0.191) & $-0.173$ (0.043) & 1.709 (0.175)\\
Pythia-160M deduped (Split A) & 0.469 (0.056) & 0.075 (0.032) & 0.544 (0.055)\\
Pythia-410M (Split A) & 0.290 (0.055) & 0.211 (0.033) & 0.502 (0.066)\\
Pythia-1B (Split A) & 0.378 (0.035) & 0.127 (0.032) & 0.505 (0.046)\\
\bottomrule
\end{tabular}
\end{table}

\paragraph{Computational profile.}
Both language studies tabulate $K=11{,}600$ intact reference atoms across $P=128$ cached generic prefixes ($KP=1{,}484{,}800$ single-position forward evaluations once per checkpoint, taking $22$\,s on one NVIDIA L40S GPU and occupying $159$\,MiB in double precision for $1{,}025$ log-probabilities and $768$-dimensional rows). Per target word, Dirichlet--multinomial screening scores occupied buckets and convex log-linear fitting optimizes a compact $256\times 1{,}025$ cached matrix; once the 768-dimensional row is installed, downstream inference requires a single standard forward pass with zero runtime overhead.

\end{document}